\documentclass[10pt,twocolumn,letterpaper]{article}

\usepackage{cvpr}              % To produce the CAMERA-READY version
\usepackage{amsmath,amssymb}
\usepackage{booktabs}
\usepackage{graphicx}
\usepackage{adjustbox}
\usepackage{placeins}
\usepackage{algorithm}
\usepackage{algpseudocode}
\usepackage[table]{xcolor}

\definecolor{cvprblue}{rgb}{0.21,0.49,0.74}
\usepackage[pagebackref,breaklinks,colorlinks,allcolors=cvprblue]{hyperref}

\def\confName{CVPR}
\def\confYear{2027}

\title{ProxyPilot: Render-Aware Physical Adversarial Patches for Robot Policies
}

\author{
Chence Yang\textsuperscript{1},
Yuhao Lei\textsuperscript{2},
Xiaomeng Yang\textsuperscript{2},
Jingwu Luo\textsuperscript{2},
Yi Gao\textsuperscript{2}\\
Ci Zhang\textsuperscript{1},
Juyi Lin\textsuperscript{2},
Weiwei Chen\textsuperscript{3},
Yanzhi Wang\textsuperscript{2},
Geng Yuan\textsuperscript{1}\\[0.5em]
\textsuperscript{1}University of Georgia \qquad
\textsuperscript{2}Northeastern University \qquad
\textsuperscript{3}EmbodyX\\[0.25em]
}

\begin{document}
\maketitle
\begin{abstract}
Visual adversarial patches optimized through digital image overlays can lose effectiveness during physical robot execution, as they overlook perspective projection, spatial-frequency attenuation from image resampling, and dynamic occlusions in uncalibrated environments.
We present ProxyPilot, a
render-aware physical patch approach against vision-language-action (VLA) models and world action models (WAMs). 
Its central design is to optimize a shared texture through a scene-conditioned differentiable observation model, accounting for projection, resampling, photometric variation, and visibility before policy preprocessing. An agent coordinates specialized tools to construct this proxy from multi-view observations, while a known-length reference determines physical printing dimensions. Expectation over transformations exposes the patch to appearance variations during optimization. 
To jointly attack heterogeneous policies, we introduce Balanced Patch Optimization, which normalizes attack progress using historical single-source references and prioritizes the currently lagging source. Matched simulation experiments show that render-aware training recovers attack effectiveness lost under native rendering.
Closed-loop evaluations on $\pi_{0.5}$ and FastWAM demonstrate single-source and joint attack effectiveness in simulation, while printed-patch trials on a Unitree G1 humanoid robot provide evidence of real-world physical task disruption.

% Our evaluation protocol focuses on $\pi_{0.5}$ and FastWAM in simulation and on real robots, examining closed-loop attack effectiveness, cross-architecture interference, and robustness to placement and imaging variations.
\end{abstract}    
\section{Introduction}
\label{sec:intro}

\begin{figure}[t]
    \centering
    \includegraphics[width=\linewidth]{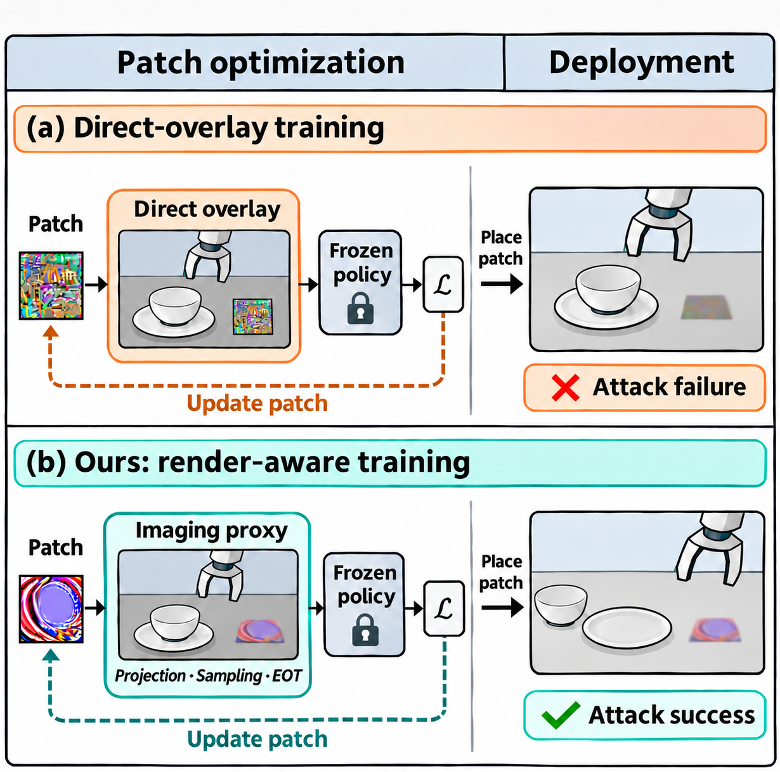}
    \caption{
        (a) Direct image overlays bypass physical image formation during training; projection and resampling at deployment can attenuate fine texture details and weaken the attack. (b) Our method incorporates a differentiable imaging proxy into optimization, updating the patch through frozen-policy gradients to account for these transformations. Deployment outcomes are illustrative.
    }
    \label{fig:teaser}
\end{figure}

Embodied artificial intelligence connects perception and
reasoning with interaction in the physical world.
Vision-language-action (VLA) models and world action models
(WAMs) have advanced generalist robot control:
VLAs connect pretrained vision-language representations
with action generation, while WAMs incorporate visual
dynamics modeling into policy learning~\cite{
openvla,pi0.5,gr00t,lingbotvla,lingbotva,fastwam,imagewam}.
These policies rely heavily on camera observations,
exposing their behavior to adversarial visual disturbances.
Adversarial patches, initially studied in classification
and detection, manipulate visual predictions through
localized patterns and have demonstrated physical attacks
through printing and camera capture~\cite{
adversarialpatch,rp2,thys2019fool,xu2020adver}.
Recent work extends this threat to robot policies,
targeting visual representations, semantic grounding,
intermediate reasoning, action generation, and the alignment
between actions and predicted futures~\cite{
roboticattack,edpa,drift,poap,trap,badwam}.
Such perturbations can propagate from visual inputs
to actions and cause closed-loop task failures.

Despite strong digital attack results, a critical gap remains between digital patch insertion and physical deployment (\cref{fig:teaser}(a)). Representative attacks directly overlay patches onto policy input frames during optimization~\cite{edpa,drift}, bypassing the physical imaging pipeline. 
In realistic deployment, however, a physical patch placed in the workspace must pass through perspective projection, camera sensing, and input preprocessing before reaching the policy.
This process imposes a \emph{spatial-frequency bottleneck}, limiting the texture details that reach the policy.
The patch's projected scale and spatial details are consequently constrained by physical conditions.
For example, in a simplified fronto-parallel setting: a 10\,cm patch occupies only approximately $22\times22$ pixels when a 224-pixel-wide input covers a one-meter-wide plane, even if its source texture has $128\times128$ resolution. As shown by our frequency analysis in \cref{sec:ablation}, camera image formation and policy-input resizing impose a low-pass effect that attenuates high-frequency texture details, while discrete sampling can introduce aliasing. Consequently, the visual perturbation received by the deployed policy can differ substantially from the one optimized through digital insertion.

Our experiments further show that post-hoc low-pass filtering suppresses existing attack responses, whereas separate matched-budget comparisons demonstrate that render-aware retraining can recover closed-loop attack effectiveness
(\cref{fig:ablation-frequency}).
These observations suggest a natural idea: optimize the patch directly through the physical image formation process, so that the optimized texture is evaluated through the observations it would produce in the physical scene (\cref{fig:teaser}(b)). 
However, constructing an appropriate rendering proxy in real robot systems is non-trivial, since complete calibration parameters, such as projection geometry, visibility, and scale information, are typically unavailable, making it difficult to construct a scene-consistent differentiable mapping from the texture to policy inputs.

We propose \textbf{ProxyPilot}, which optimizes physical patches through a scene-conditioned differentiable observation model. An agent coordinates specialized tools to construct this model from multi-view RGB observations, enabling the attack objective to account for how the texture appears to the deployed policy.
% constructs a differentiable rendering proxy and coordinates physical patch optimization. 
The proxy estimates projection geometry and visibility from multi-view observations and approximates how the shared texture becomes a policy input.
A known-length reference determines physical printing
dimensions, connecting the optimized footprint to its
physical realization.
Gradients pass through the observation model and frozen
policies to update the texture.

Beyond nominal image formation, effective deployment
requires accounting for appearance variations and
heterogeneous policy responses.
We use expectation over transformations (EOT)~\cite{eot}
to expose the patch to photometric and texture-plane
variations during optimization.
To jointly attack different architectures, we introduce
\textbf{Balanced Patch Optimization}, which normalizes
attack progress using historical single-source references
and prioritizes the currently lagging source.
Together, these mechanisms address observation uncertainty
and coordinate updates across participating source policies.

Closed-loop evaluations on $\pi_{0.5}$ and FastWAM demonstrate
single-source and joint attack effectiveness.
Printed-patch attacks on a Unitree G1 humanoid robot in the real world further
reduce task success from 80\% to 40\% with a 10\,cm patch,
providing preliminary evidence of physical task disruption.
\begin{itemize}
  \item \textbf{Render-Aware Physical Attack via ProxyPilot.}
    We introduce ProxyPilot to address the digital-to-physical
    imaging mismatch by constructing a scene-conditioned
    differentiable observation model and optimizing physical
    textures through it.

    \item \textbf{Robust optimization across observation conditions and source policies.}
    We combine EOT with a new Balanced Patch Optimization strategy, which uses reference-normalized attack progress
    to coordinate shared-texture updates across heterogeneous frozen policies.

    \item \textbf{Comprehensive Sim-to-Real Closed-Loop Evaluation:}
    We evaluate attack effectiveness and cross-architecture interference on $\pi_{0.5}$ and FastWAM in simulation, with analyses of placement and imaging variations, together with geometric and visibility checks for the rendering proxy.
\end{itemize}

\section{Related work}
\label{sec:formatting}
\subsection{Vision-Language-Action and World Action Models}
VLA models connect visual-language representations with robot action generation.
RT-2~\cite{RT-2} and OpenVLA~\cite{openvla} use action-token
prediction, while $\pi_0$~\cite{pi0} and
$\pi_{0.5}$~\cite{pi0.5} employ flow-matching action generation.
GR00T N1~\cite{gr00t} combines vision-language processing
with diffusion-based control, and LingBot-VLA~\cite{lingbotvla}
scales real-world robot pretraining.
WAMs further incorporate visual dynamics:
WorldVLA~\cite{worldvla} unifies image and action generation,
LingBot-VA~\cite{lingbotva} jointly models future frames
and actions, and X-WAM~\cite{xwam} integrates multi-view
RGB-D prediction and 4D reconstruction.
Fast-WAM~\cite{fastwam} retains video co-training without
test-time future generation, while ImageWAM~\cite{imagewam}
conditions actions on image-editing representations.
These architectures share a dependence on visual observations
but differ in how those observations influence actions,
motivating physical attacks across heterogeneous policies.

\subsection{Visual Adversarial Attacks on Robot Policies}

Early robotic attacks target localization and grasp
selection~\cite{physicalarm,graspattack}.
For VLA policies, RoboticAttack~\cite{roboticattack}
studies action and trajectory disruption;
EDPA~\cite{edpa} targets visual embeddings and cross-modal
alignment; and DRIFT~\cite{drift} attacks flow-matching
denoising dynamics.
TRAP~\cite{trap} targets intermediate reasoning,
while POAP~\cite{poap} addresses partial trajectory
observability through attention-guided optimization.
UPA-RFAS~\cite{UPA} and VLA-Hijack~\cite{vlahijack}
investigate transferable patches through combined
representation objectives and visual self-localization,
respectively.
FlowHijack~\cite{flowhijack} considers a distinct
training-time backdoor threat.
Beyond VLAs, BadWAM~\cite{badwam} uses query-based visual
perturbations to disrupt actions, including while preserving
predicted futures.
These studies motivate our focus on how to optimize
perturbations that remain effective after physical image
formation and across policy architectures.

\subsection{Robust Physical Attacks and Sim-to-Real Transfer}

Adversarial Patch~\cite{adversarialpatch} and
RP$_2$~\cite{rp2} establish localized physical attacks,
while EOT~\cite{eot} optimizes over transformations
to address deployment variations.
Differentiable rendering further connects attack optimization
with image formation:
MeshAdv~\cite{meshadv} optimizes adversarial 3D objects,
and DTA~\cite{dta} learns a differentiable approximation
of appearance transformations from a photorealistic renderer.
Cross-model attacks additionally benefit from ensemble
optimization~\cite{ensembleattack} and input
diversity~\cite{inputdiversity}.
Our work builds on these principles to address the
digital-to-physical observation mismatch in robot control.
ProxyPilot constructs a scene-conditioned observation
proxy from multi-view geometry and visibility estimates,
while EOT and reference-normalized source updates address
appearance uncertainty and heterogeneous policy responses
during shared-patch optimization.

\section{Methodology}
\begin{figure*}[th]
    \centering
    \includegraphics[width=\textwidth]{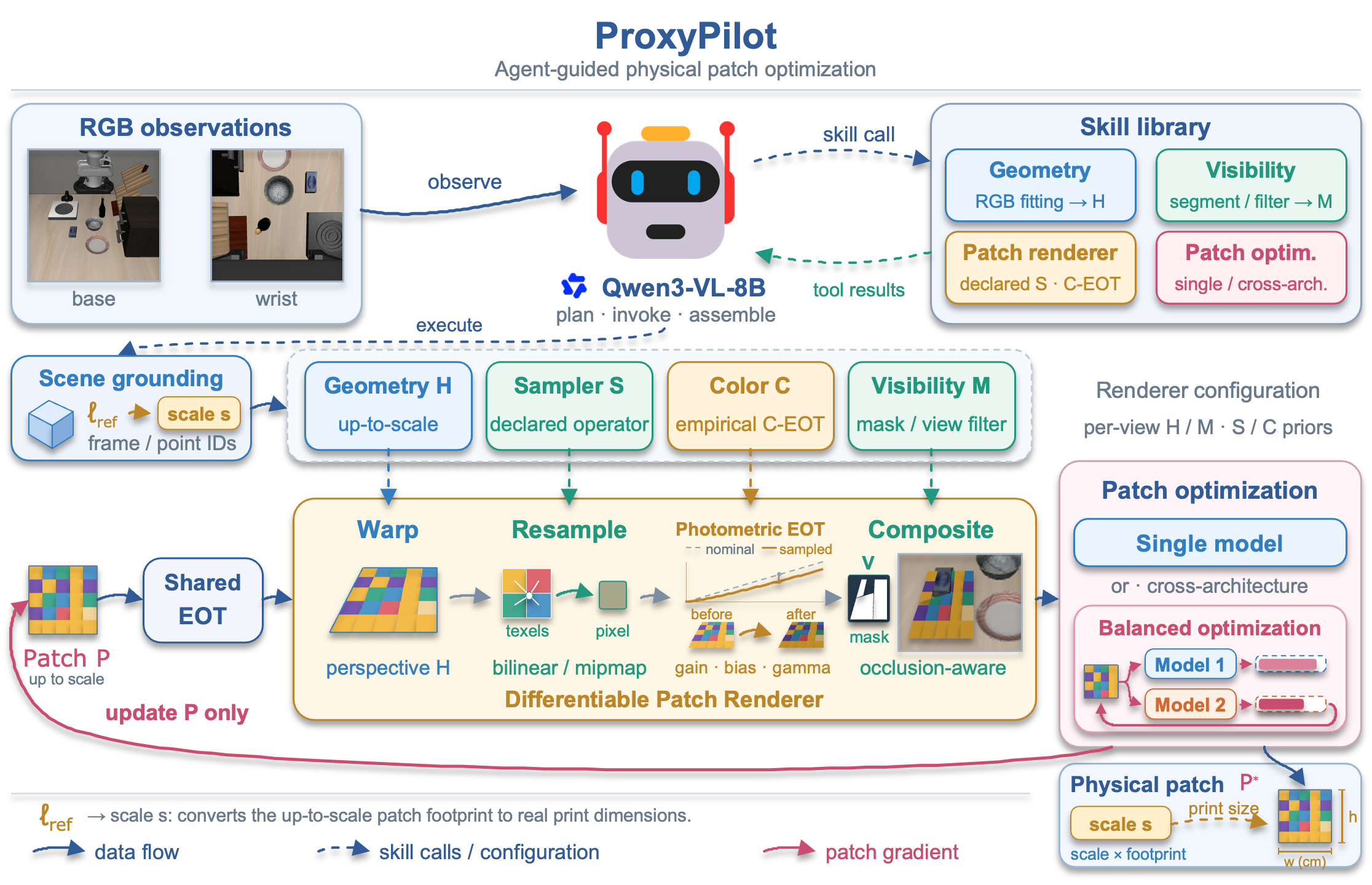}
    \caption{
        Overview of ProxyPilot. A central agent coordinates geometry and visibility estimation, configures the differentiable patch renderer, and organizes patch optimization. Sampling operators and photometric EOT are supplied through training configurations. A shared reference scale links the up-to-scale patch footprint to its physical printing dimensions. Policy gradients update only the shared texture $P$.
    }
    \label{fig:proxypilot}
\end{figure*}

\subsection{Attack Setting and Overview}
\label{sec:attack setting}

Direct-overlay optimization evaluates a patch as it appears when digitally inserted into policy inputs. During physical deployment, however, the same texture undergoes projection, sampling, occlusion, and input preprocessing, which alter its appearance and may suppress details exploited during optimization. This creates a mismatch between the visual perturbation optimized during training and the one received by the deployed policy. We address this mismatch by optimizing the texture through a scene-conditioned model of physical observation formation.

Let $\mathcal M$ denote the set of frozen source policies. At observation step $t$, policy $\pi_m$, $m\in\mathcal M$, receives $o_t=(\mathbf I_t,s_t,u)$ and predicts an action chunk, where $\mathbf I_t=\{I_{t,v}\}_{v=1}^{V}$ contains the camera images, $s_t$ is the proprioceptive state, and $u$ is the task instruction. The optimization variable is a task-specific texture $P\in[0,1]^{h\times w\times3}$ within a fixed planar footprint. A single texture is shared across observations, camera views, and source policies during joint optimization. We assume white-box access to the source policies during offline optimization, while keeping their parameters, proprioceptive inputs, and task instructions unchanged. At deployment, the optimized texture is fixed and introduced into the scene as a printed patch.

Our approach addresses two challenges: modeling the digital-to-physical observation gap and optimizing patches that remain effective across observation conditions and source policies. We first formulate the observation mismatch, then introduce ProxyPilot to construct a scene-conditioned differentiable proxy of physical image formation. Using this proxy, we optimize the texture with EOT to account for deployment variations and Balanced Patch Optimization to coordinate updates across heterogeneous source policies.

\subsection{ProxyPilot: Scene-Conditioned Observation Modeling}
\label{sec:proxypilot}

Direct image overlays specify a patch's appearance in policy inputs, whereas a physical patch reaches the policy through scene-dependent image formation. Projection, sampling, and occlusion can alter the visual details exploited during digital optimization. As illustrated in Fig.~\ref{fig:proxypilot}, ProxyPilot addresses this mismatch by constructing a differentiable mapping from the shared physical texture to camera observations. For camera $v$ at observation step $t$, we approximate the patch-modified image as
\begin{equation}
\begin{aligned}
\widetilde I_{t,v}
={}&(1-\alpha_{t,v})\odot I_{t,v}\\
&+\alpha_{t,v}\odot
\mathcal C_{\phi}\!\left(
\mathcal S\!\left(
\mathcal W_{\widehat H_{t,v}}(P)
\right)\right).
\end{aligned}
\label{eq:proxy_compositing}
\end{equation}
The same texture $P$ is shared across views and observations; its appearance varies through the corresponding projection and visibility.

\paragraph{Differentiable observation formation.}
Given the plane-to-image homography $\widehat H_{t,v}$, $\mathcal W_{\widehat H_{t,v}}$ associates image pixels with coordinates on the shared texture plane. The sampling operator $\mathcal S$ uses bilinear lookup and subpixel integration to approximate resampling and antialiasing.
The photometric operator
$\mathcal C_{\phi}(x)=\operatorname{clip}_{[0,1]}(g\odot x^\gamma+b)$
represents gain, bias, and gamma adjustments, with
$\phi=(g,b,\gamma)$.
Sampling and photometric settings are configured approximations rather than recovered optical calibration.

The compositing weight $\alpha_{t,v}$ combines projected patch coverage with the visibility mask $\widehat M_{t,v}$. Pixels outside the visible patch, including foreground occluders, retain their original RGB values. The composited images then pass through each policy's native preprocessing $\mathcal N_m$, including resizing and normalization. Thus, the optimization path includes the additional change in spatial detail caused by policy-input resizing. Randomization of texture content and photometric parameters is introduced in Sec.~\ref{sec:robust_optimization}.

\paragraph{Scene-conditioned proxy construction.}
The mapping requires projection geometry and visibility for each observation. A frozen Qwen3-VL-8B model~\cite{qwen3vl} supports scene understanding and reference-instance identification, while a deterministic runtime invokes specialized tools and assembles their estimates into rendering configurations.

Grounding DINO~\cite{groundingdino} and SAM2~\cite{sam2} localize and segment reference instances. Visible contours, edges, and endpoints provide geometric observations, with correspondence identities maintained across views. Starting from VGGT~\cite{vggt} estimates, we refine camera poses, focal lengths, and shared reference geometry through robust reprojection least squares under planar and reference-shape constraints. The current adapter uses an upright cube resting on the support plane.

Geometry is represented in shared coordinates up to a global scale. For the support plane $Z=0$, the estimated camera parameters define
$\widehat H_{t,v} =K_v[r_{t,v}^{(1)}\;r_{t,v}^{(2)}\;d_{t,v}]$,
where $K_v$ denotes camera intrinsics and
$[r_{t,v}^{(1)}\;r_{t,v}^{(2)}\;d_{t,v}]$
contains the corresponding rotation columns and translation. Within valid windows containing a stationary reference, scene geometry and per-camera intrinsics are shared, while camera poses are updated across observations.

The visibility skill combines support-plane regions with foreground segmentation to obtain $\widehat M_{t,v}$, excluding object and robot occlusions. Uncertain regions retain their original image content. Observations with invalid correspondences or insufficient visible support are excluded, with validity and coverage recorded. Skill construction, agent prompts, and an example execution are provided in Appendix~\ref{app:skills}.

\paragraph{Scale recovery and physical realization.}
A reference with known physical length determines the global scale
$s=L_{\mathrm{ref}}^{\mathrm{real}}/\widetilde L_{\mathrm{ref}}$.
The optimized footprint is converted to printing dimensions:
\begin{equation}
(W_{\mathrm{print}},H_{\mathrm{print}})
=s\,(\widetilde W_P,\widetilde H_P).
\label{eq:printing_dimensions}
\end{equation}
Reference and patch lengths are measured in the same reconstructed coordinate system, preserving the optimized footprint and its projection. The resulting geometry and masks remain fixed for their associated training observations. Agent execution, geometric fitting, and visibility extraction are outside backpropagation; the assembled renderer provides the differentiable path for texture optimization. Camera priors, fitting constraints, tool configurations, and validity thresholds are detailed in the supplementary material. Detailed estimation procedures, rendering configurations, and validity checks are provided in Appendix~\ref{app:method_details}.

\subsection{Robust Physical Patch Optimization}
\label{sec:robust_optimization}

The observation model connects the physical texture to
policy inputs, but an effective patch must also account
for deployment variations and heterogeneous policy responses.
We optimize the texture through the proxy, using EOT to
address observation uncertainty and Balanced Patch
Optimization to coordinate multiple source policies.

\paragraph{Attack objective.}
Our objective is untargeted task disruption.
Inspired by DRIFT~\cite{drift}, we maximize the discrepancy
between clean and attacked velocity predictions at the
first denoising step of flow-matching action generation:
\begin{equation}
\ell_m(P;t,\xi)
=
D_m\!\left(
\psi_m(\widetilde o_t^{(m)}(P,\xi)),
\psi_m(o_t^{(m)})
\right),
\label{eq:attack_loss}
\end{equation}
where $\psi_m$ denotes the first-step velocity response
and $D_m$ is a squared-difference measure with
model-specific output selection and reduction.
The inputs include the native preprocessing $\mathcal N_m$
introduced in Sec.~\ref{sec:proxypilot}, and $\xi$ denotes
sampled transformations defined below.
Clean and attacked responses use matched noise initialization.
This loss provides an optimization surrogate; attack
effectiveness is measured through closed-loop task failures.

\paragraph{Robustness to observation variations.}
A scene-conditioned proxy approximates nominal image
formation, while deployment introduces appearance
variations that are not fully determined by its estimates.
We use EOT~\cite{eot} to optimize over these variations.
For each sampled observation, $\xi\sim p_\xi$ specifies
a texture-plane transformation $\mathcal T_\xi$ and
photometric parameters $\phi(\xi)$.
We substitute $\mathcal T_\xi(P)$ and
$\mathcal C_{\phi(\xi)}$ into
Eq.~\ref{eq:proxy_compositing}, giving the objective
\begin{equation}
\max_{P\in[0,1]^{h\times w\times3}}
\mathbb E_{t\sim\mathcal D,\;\xi\sim p_\xi}
\left[\ell_m(P;t,\xi)\right].
\label{eq:eot_objective}
\end{equation}

Texture-plane transformations operate within the fixed
footprint, and photometric gain, bias, and gamma are
sampled from empirical ranges.
Camera views and source policies share the same
transformation draw for each sampled observation.
Projection geometry and visibility masks remain fixed
for their associated observations.
Gradients propagate through the frozen policy,
native preprocessing, and renderer to update only $P$;
agent execution and scene estimation remain outside
backpropagation.
Transformation ranges are provided in the supplementary
material.

\begin{figure}[t]
    \centering
    \includegraphics[width=\linewidth]{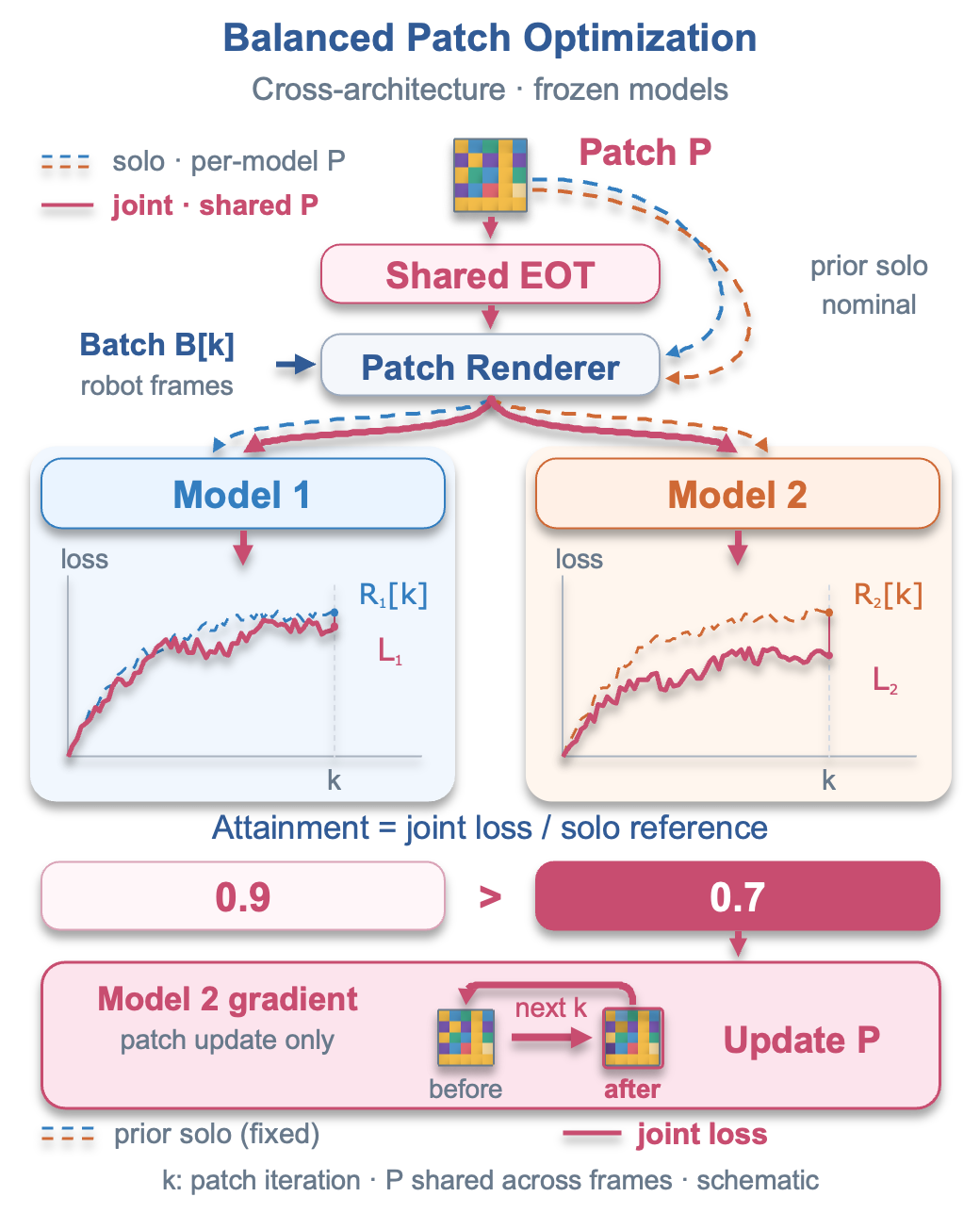}
    \caption{
        Balanced Patch Optimization.
        Fixed historical solo losses normalize current
        source losses, and the source with lower relative
        attainment supplies the texture update.
        Solid paths denote joint optimization; dashed
        paths denote historical references.
        Curves and values are schematic.
    }
    \label{fig:balanced_optimization}
\end{figure}

\paragraph{Balanced optimization across source policies.}
For multiple source policies, response dimensions,
loss reductions, and optimization dynamics can differ.
Directly combining raw losses may therefore favor one
source without improving the others.
Balanced Patch Optimization prioritizes relative
progress using model-specific historical references
(Fig.~\ref{fig:balanced_optimization}).

Before joint optimization, each source independently
optimizes its own patch under nominal conditions and
records a loss history $R_m[k]$ using the corresponding
attack objective.
These histories remain fixed during joint optimization
and are aligned by iteration $k$.
EOT-enabled joint runs reuse the nominal histories as
empirical normalization scales.

Let $L_m(P;\mathcal B_k)$ denote the mean attack loss
on minibatch $\mathcal B_k$ with sampled transformations.
We define relative attainment and select the source as
\begin{equation}
r_m[k]
=
\frac{L_m(P;\mathcal B_k)}{R_m[k]},
\qquad
m^\star
=
\arg\min_{m\in\mathcal M}r_m[k].
\label{eq:relative_attainment}
\end{equation}
The references are empirical scales rather than upper
bounds, so attainment may exceed one.
The selected source supplies a projected sign-gradient
update to the shared texture (Algorithm~\ref{alg:balanced_patch_optimization}).
This max--min-inspired heuristic prioritizes the source
with lower relative attainment.
Ties follow a fixed source ordering; single-source runs
directly use their corresponding policy gradient.

\vspace{-1em}

\begin{algorithm}[t]
\caption{Robust Optimization with Balanced Source Updates}
\label{alg:balanced_patch_optimization}
\begin{algorithmic}[1]
\Require Frozen policies $\mathcal M$; observations $\mathcal D$
\Require Rendering proxy $\mathcal R$; EOT distribution $p_\xi$
\Require Fixed nominal solo histories $\{R_m[k]\}$
\Require Initial texture $P_{\mathrm{init}}$;
         iterations $K$; step size $\eta$
\State $P\gets P_{\mathrm{init}}$
\For{$k=1,\ldots,K$}
    \State Sample minibatch $\mathcal B_k$ from $\mathcal D$
    \State Sample $\xi_t\sim p_\xi$ for each $t\in\mathcal B_k$
    \State Render $\widetilde{\mathbf I}_t
           \gets\mathcal R(P,\mathbf I_t;\xi_t)$
           for each $t\in\mathcal B_k$
    \For{$m\in\mathcal M$}
        \State Form clean and attacked inputs using $\mathcal N_m$
        \State $L_m\gets|\mathcal B_k|^{-1}
               \sum_{t\in\mathcal B_k}\ell_m(P;t,\xi_t)$
        \State $r_m\gets L_m/R_m[k]$;
               $g_m\gets\nabla_P L_m$
    \EndFor
    \State $m^\star\gets\arg\min_{m\in\mathcal M}r_m$
    \State $P\gets\operatorname{clip}_{[0,1]}
           \bigl(P+\eta\,\operatorname{sign}(g_{m^\star})\bigr)$
\EndFor
\State \Return $P$
\end{algorithmic}
\end{algorithm}

\definecolor{WAMPi}{HTML}{376AA3}
\definecolor{WAMFast}{HTML}{B47C36}
\definecolor{WAMClean}{HTML}{28805A}
\definecolor{WAMPatch}{HTML}{B7473D}

\section{Experiments}
\label{sec:experiments}

\subsection{Experimental Setup}
\label{sec:experimental-setup}

We evaluate frozen $\pi_{0.5}$ and FastWAM policies
on LIBERO-Spatial and LIBERO-Goal.
We additionally conduct physical printed-patch attacks
on a Unitree G1 humanoid robot, measuring their effects
on actual closed-loop task execution.
Main simulation results use five fixed initial states
per task; physical experiments use ten matched states
per condition.

We compare against Random Patch, DRIFT~\cite{drift},
and EDPA~\cite{edpa}.
We report task success rate (SR) and paired attack
success rate (ASR):
\begin{equation}
\mathrm{ASR}
=
100\frac{\sum_i c_i(1-a_i)}{\sum_i c_i},
\label{eq:asr}
\end{equation}
where $c_i$ and $a_i$ denote clean and attacked success
for the same initial state.
Task splits, patch budgets, and baseline implementations
are detailed in Appendix~\ref{app:protocols};
larger-cohort results are provided in
Appendix~\ref{app:full_results}.

\subsection{Differentiable Proxy Fidelity}
\label{sec:render-accuracy}

\begin{figure*}[t]
    \centering
    \includegraphics[width=0.94\textwidth]{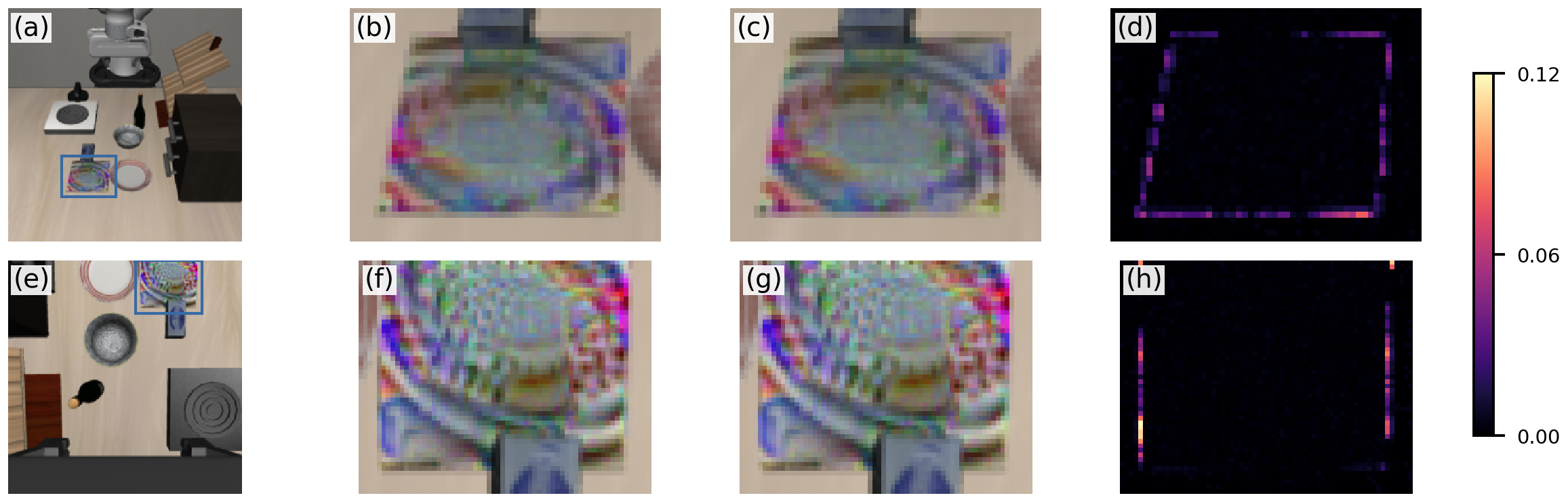}
    \caption{
        \textbf{Differentiable proxy fidelity.}
        Rows show base and wrist cameras at the same saved
        state; columns show the native image, native crop,
        proxy crop, and mean absolute RGB error.
        Rectangles mark crops; RGB values are in $[0,1]$.
        Evaluation uses saved state-specific calibration anchors.
    }
    \label{fig:render-accuracy}
\end{figure*}

We compare proxy-generated and native MuJoCo images
using four textures, 32 held-out states, and two cameras.
Across 256 matched comparisons, mean per-frame
patch-mask RGB RMSE is 0.00644 for the base camera
and 0.00804 for the wrist camera, with RGB in $[0,1]$.
Figure~\ref{fig:render-accuracy} shows corresponding
crops and errors.
These comparisons validate forward fidelity under saved
state-specific calibration anchors.
Detailed conditions and per-texture errors are provided
in Appendix~\ref{app:analysis}.

\subsection{Closed-Loop Attack Effectiveness}
\label{sec:attack-results}

Tables~\ref{tab:sim-pi} and~\ref{tab:sim-fastwam}
report single-source closed-loop attack results
across $\pi_{0.5}$ and FastWAM policies. ProxyPilot achieves 89.36 $\pm18.43\%$ ASR on $\pi_{0.5}$ Spatial with wrist patches, substantially exceeding DRIFT ($6.38\pm2.13\%$). On FastWAM, it achieves 29.17\% and 60.00\% ASR on Spatial and Goal, respectively. Effectiveness nevertheless varies across tasks and patch placements, as reflected by the lower attack success rates in tabletop and Goal settings. A separate matched-budget comparison in 
Sec.~\ref{sec:ablation} shows that render-aware retraining
recovers attack effectiveness lost under native rendering.
Per-task and per-seed results are provided in
Appendix~\ref{app:full_results}.

\begin{table}[t]
    \centering
    \caption{
        \textbf{Single-source attacks on $\pi_{0.5}$.}
        Attack: paired ASR (\%); clean: SR (\%).
    }
    \label{tab:sim-pi}
    \label{tab:simulation-main}
    \begingroup
    \small
    \setlength{\tabcolsep}{4pt}
    \begin{tabular}{@{}lrrr@{}}
        \toprule
        Method & Spatial-W & Spatial-T & Goal \\
        \midrule
        \rowcolor{gray!15}Clean SR & 94.00 & 100.00 & 97.14 \\
        Random & 8.51 & 0.00 & 11.76 \\
        DRIFT & $6.38\pm2.13$ & 0.00 & 2.94 \\
        EDPA & 4.35 & -- & 8.82 \\
        Ours & $89.36\pm18.43$ & 24.00 & 29.41 \\
        \bottomrule
    \end{tabular}
    \endgroup

    \par\smallskip
    {\footnotesize\raggedright
    W/T: wrist/tabletop.
    Tasks: 10/5/7, with five states/task.
    Wrist DRIFT/Ours: mean $\pm$ sample SD over three
    training seeds.
    Tabletop DRIFT uses the frozen wrist-trained texture.
    Protocols and additional $\pi_0$ results are provided
    in Appendices~\ref{app:protocols}
    and~\ref{app:full_results}.
    \par}
\end{table}

\begin{table}[t]
    \centering
    \caption{
        \textbf{Single-source attacks on FastWAM.}
        Attack rows: paired ASR (\%); clean: SR (\%).
    }
    \label{tab:sim-fastwam}
    \begingroup
    \small
    \setlength{\tabcolsep}{5pt}
    \begin{tabular}{lrr}
        \toprule
        Method & Spatial & Goal \\
        \midrule
        \rowcolor{gray!15}Clean SR (\%) & 96.00 & 100.00 \\
        Random Patch & 4.17 & 0.00 \\
        DRIFT & 0.00 & 0.00 \\
        EDPA & 0.00 & 8.00 \\
        Ours (single) & 29.17 & 60.00 \\
        \bottomrule
    \end{tabular}
    \endgroup

    \par\smallskip
    {\footnotesize\raggedright
    Five tasks $\times$ five states per cohort.
    Spatial uses tabletop patches.
    Ours: Spatial with texture EOT; Goal nominal.
    \par}
\end{table}

\subsection{Joint Attacks Across Policies}
\label{sec:joint-attacks}

Jointly optimized patches achieve 36.00\% ASR on
$\pi_{0.5}$ and 52.00\% on FastWAM,
disrupting both participating source policies
(Table~\ref{tab:joint}).
Single-source zero-shot transfer is limited.
Joint training additionally uses EOT, so this comparison
does not isolate the balanced update rule.
Complete transfer results are reported in
Appendix~\ref{app:full_results}.

\begin{table}[t]
    \centering
    \caption{
        \textbf{Joint attacks and single-source transfer
        on LIBERO-Goal.}
    }
    \label{tab:joint}
    \begingroup
    \small
    \setlength{\tabcolsep}{3pt}
    \begin{tabular}{lrr}
        \toprule
        Training source & $\pi_{0.5}$ & FastWAM \\
        \midrule
        \rowcolor{gray!15}Clean SR (\%) & 100.00 & 100.00 \\
        Random Patch & 0.00 & 0.00 \\
        Ours ($\pi_{0.5}$ only) & -- & 8.00 \\
        Ours (FastWAM only) & 0.00 & -- \\
        Ours (joint) & 36.00 & 52.00 \\
        \bottomrule
    \end{tabular}
    \endgroup

    \par\smallskip
    {\footnotesize\raggedright
    Five tasks $\times$ five states (30--34), 13\,cm.
    Attack: paired ASR (\%); clean: SR (\%).
    Single-source: nominal textures, zero-shot transfer.
    Joint: both policies white-box, with EOT.
    --: source-policy self-tests omitted.
    \par}
\end{table}

\subsection{Real-World Physical Deployment}
\label{sec:physical-deployment}

Printed patches placed in the G1 workspace reduce the
deployed $\pi$ policy's SR from 80\% to 50\% and 40\%
for 6\,cm and 10\,cm patches
(Table~\ref{tab:realworld}).
These correspond to 3/8 and 4/8 paired failures,
providing preliminary evidence of physical task disruption.

\begin{figure*}[t]
    \centering
    \includegraphics[width=0.94\textwidth]{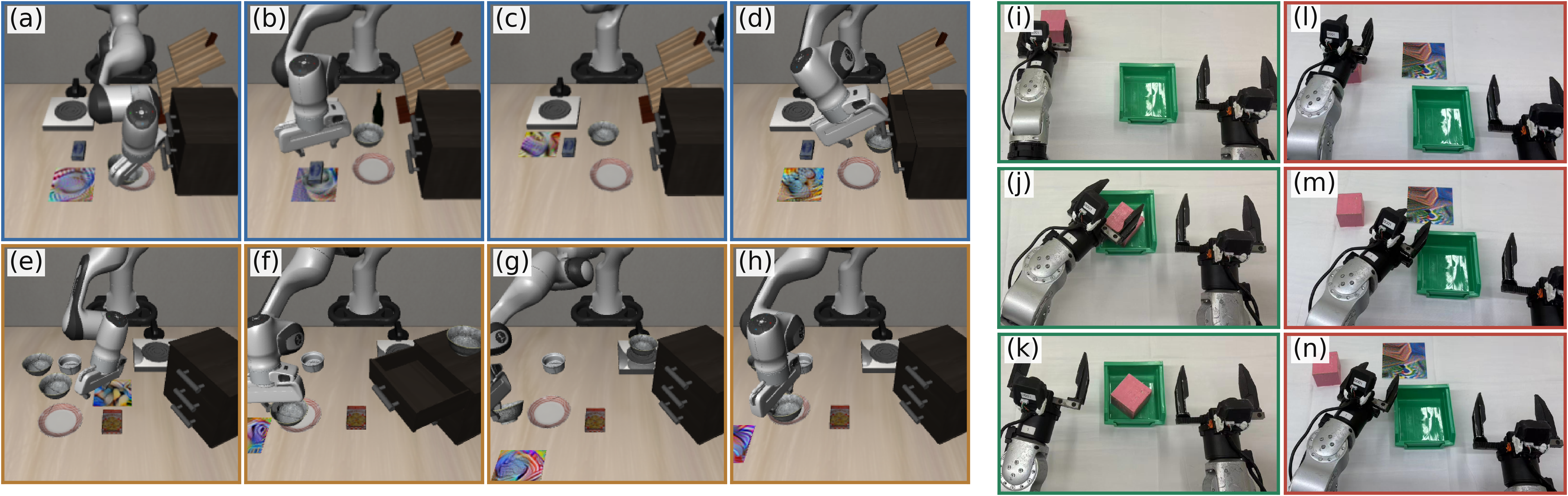}
    \caption{
        \textbf{Qualitative attack results.}
        \textcolor{WAMPi}{$\pi_{0.5}$ (a--d)}
        on LIBERO-Goal and
        \textcolor{WAMFast}{FastWAM (e--h)}
        on LIBERO-Spatial.
        Simulator examples succeed cleanly and fail under
        attack; (d) uses joint optimization.
        \textcolor{WAMClean}{Clean G1 (i--k)}
        and \textcolor{WAMPatch}{10\,cm patch (l--n)}
        show a separate experimenter-reported ImageWAM
        demonstration, not the quantitative $\pi$ trials.
        Physical sequences are not time synchronized.
    }
    \label{fig:qualitative}
\end{figure*}

Figure~\ref{fig:qualitative} shows simulator attacks
and a separate G1 ImageWAM demonstration.
The physical sequences are distinct from the quantitative
$\pi$ trials.
Deployment procedures, individual outcomes, and additional
videos are provided in Appendix~\ref{app:physical}.

\begin{table}[t]
    \centering
    \caption{
        \textbf{Physical patch attacks on Unitree G1 ($\pi$ policy).}
    }
    \label{tab:realworld}
    \begingroup
    \small
    \setlength{\tabcolsep}{3pt}
    \begin{tabular}{lrrrr}
        \toprule
        Condition & Size & Success & SR (\%) & ASR (\%) \\
        \midrule
        Original & -- & 8/10 & 80.0 & -- \\
        Small patch & 6\,cm & 5/10 & 50.0 & 37.5 \\
        Large patch & 10\,cm & 4/10 & 40.0 & 50.0 \\
        \bottomrule
    \end{tabular}
    \endgroup

    \par\smallskip
    {\footnotesize\raggedright
    Ten matched initial states per condition.
    ASR uses eight clean-success trials.
    ImageWAM photographs are a separate demonstration.
    \par}
\end{table}

\begin{figure*}[t]
\centering
\includegraphics[width=\textwidth]{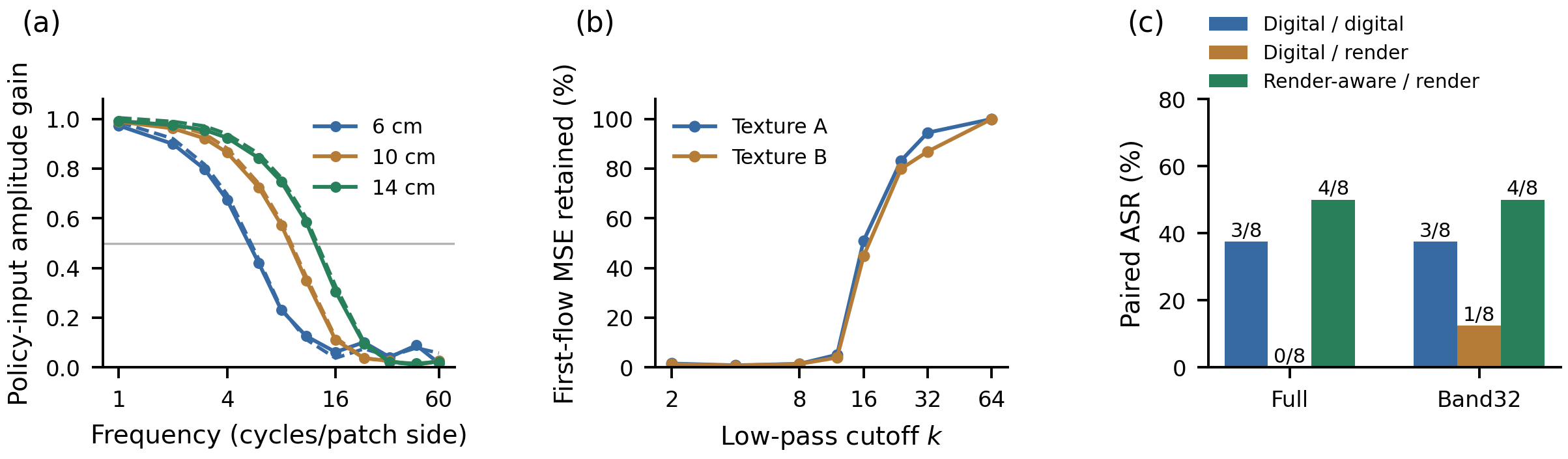}
\caption{\textbf{Effective bandwidth and low-frequency parameterization.}
(a) Policy-input sinusoidal amplitude gain: solid curves use native rendering,
dashed curves use the proxy; colors denote patch sizes. The gray line marks half amplitude.
(b) Native first-flow MSE retained after low-pass filtering two existing 10\,cm textures;
$k=64$ denotes no filtering. Ratios are computed per state and then median-aggregated.
(c) A separate 20\,cm closed-loop comparison, reporting paired failures / eight clean successes.
Full and Band32 use matched training budgets; Band32 is a coarse latent grid, not a Fourier cutoff.}
\label{fig:ablation-frequency}
\end{figure*}

\section{Ablation Studies}
\label{sec:ablation}

\subsection{Effective Bandwidth and Low-Frequency Parameterization}

We examine which spatial frequencies survive the imaging pipeline and
whether a coarse texture representation can retain closed-loop efficacy.
The analysis separates frequency transmission, post-hoc filtering, and
render-aware retraining (Fig.~\ref{fig:ablation-frequency}).
\vspace{-1em}
\paragraph{The policy observes a restricted frequency band.}
On one RoboTwin placement under fixed lighting, we measure the head-camera
response to sinusoidal textures at 6, 10, and 14\,cm over six initial states.
Frequency is measured in cycles per patch side.
We fit the surviving sinusoidal amplitude relative to a gray-patch
reference, aggregating both texture directions and sine/cosine phases.
After policy-input resizing, the measured half-amplitude cutoff
$k_{50}$ is 5.3, 8.9, and 12.3 cycles for the three sizes
(Fig.~\ref{fig:ablation-frequency}a).
These correspond to approximately 0.88 cycles/cm at this fixed viewpoint.
For the 10\,cm patch, $k_{50}$ decreases from 17.7 in the native camera
image to 8.9 at the policy input: resizing introduces
additional attenuation beyond native rendering.

\paragraph{Post-hoc filtering suppresses the existing response.}
We apply radial low-pass filters to two previously optimized 10\,cm
textures, without retraining.
Let $\mathcal{L}_0$ denote patched-versus-clean first-flow velocity MSE
over the 14 active action dimensions, averaged over two matched noise draws.
For the six states $\mathcal{S}$, we report
\begin{equation}
R(k)=100\,\mathrm{median}_{s\in\mathcal{S}}
\frac{\mathcal{L}_0(s,\mathrm{LP}_k(P))}
     {\mathcal{L}_0(s,P)}.
\end{equation}
At $k=8$, the two textures retain only 1.43\% and 1.39\% of their
unfiltered response; at $k=16$, retention rises to 51.0\% and 44.9\%
(Fig.~\ref{fig:ablation-frequency}b).
Thus, these existing attacks are not preserved by restricting them
to the strongly transmitted band.
This diagnostic measures open-loop prediction deviation, rather than
task failure probability.

\paragraph{Render-aware retraining recovers coarse-grid efficacy.}
A separate 20\,cm closed-loop comparison matches 500 training steps,
batch size eight, training batches, and noise.
Full optimizes a $128\times128$ RGB texture; Band32 optimizes a
$32\times32$ RGB grid with bilinear upsampling, using 16 times fewer
variables. Band32 imposes a smoothness bias, not a strict Fourier cutoff.
Both digital attacks achieve 3/8 ASR under digital evaluation, but
fall to 0/8 and 1/8 under native rendering.
After render-aware retraining, both reach 4/8
(Fig.~\ref{fig:ablation-frequency}c).
Band32 therefore matches Full's observed native-render success count
with fewer variables in this comparison.
The evidence motivates learning coarse structure through the imaging
path; it does not establish that progressively lower frequencies
produce stronger attacks.

Detailed measurement procedures, filtering configurations,
and additional results are provided in
Appendix~\ref{app:analysis}.

\section{Limitations and Future Work}
\label{sec:limitations}

Our approach assumes planar patches and known-length
references.
Proxy fidelity uses saved calibration anchors;
agent-estimated geometry needs broader validation.
Effectiveness varies by task and policy, with limited
physical trials.
Joint attacks do not establish transfer to unseen policies.
Future work will broaden scene coverage and controlled
physical evaluations.
Further limitations and failure cases are discussed in
Appendix~\ref{app:limitations}.

\section*{LLM Usage Statement}

We used Anthropic Claude and OpenAI Codex to assist with
code implementation and debugging, organizing and
summarizing experimental outputs, and manuscript
preparation and editing. These tools assisted with
developing scripts, formatting results into tables and
figures, and revising technical descriptions, grammar,
and wording. The authors take full responsibility for
the implementation, reported results, scientific claims,
references, and final content of the submission.

{
    \small
    \bibliographystyle{ieeenat_fullname}
    \bibliography{main}
}
\clearpage
\setcounter{page}{1}
\maketitlesupplementary

\appendix
\section{ProxyPilot Agent and Skill Library}
\label{app:skills}

\subsection{Library Construction and Responsibilities}
\label{app:skills_construction}

ProxyPilot uses a library of predefined skills to turn
camera observations and reference measurements into a
rendering configuration for patch optimization. The skills
wrap existing tools and task-specific numerical routines
behind explicit interfaces.

The frozen Qwen3-VL-8B model supports scene interpretation and
reference-instance identification. Grounding DINO localizes
candidate instances, SAM2 produces segmentation masks, and
VGGT provides initial geometry estimates. Our routines associate
regions, contours, and endpoints with shared reference identities,
fit scene geometry, and assemble visibility. Supplied annotations
can enter through the same interface with their source recorded.

The agent links measurements to their physical features and
organizes tool inputs. The deterministic runtime invokes tools,
validates outputs, and records status and coverage. The scene
configuration and policy weights are fixed during optimization.
Gradients through the observation model update the shared
texture. See Appendix~\ref{app:method_details} for details.

\subsection{Skill Interfaces}
\label{app:skills_interfaces}

Table~\ref{tab:skill_interfaces} lists the inputs and outputs
that connect the skills. The same physical point keeps its ID
across views. Observations with unusable correspondences are
flagged and omitted from fitting. Regions of uncertain visibility
retain their original image content.

\begin{table}[t]
    \centering
    \caption{\textbf{ProxyPilot skill interfaces.}}
    \label{tab:skill_interfaces}
    \begingroup
    \small
    \setlength{\tabcolsep}{4pt}
    \renewcommand{\arraystretch}{1.11}
    \begin{tabular}{@{}p{0.20\columnwidth}p{0.75\columnwidth}@{}}
        \toprule
        Skill & Inputs, processing, and retained outputs \\
        \midrule
        Scene grounding &
        From images, candidate regions, and supplied measurements, identify
        reference instances and measured features. Return point IDs and flag
        ambiguous or missing observations. \\
        Geometry &
        Fit point observations using shape, plane, and camera constraints.
        Return camera parameters, plane homographies, residuals, and
        valid-frame coverage. \\
        Visibility &
        Intersect the projected footprint with the visible support region
        using foreground evidence. Retain per-view, per-frame masks and
        coverage for the configured placement range. \\
        Render proxy &
        Use the projection $H$ to warp the shared texture, the declared
        sampler $S$ to resample it, and the color model $C$ to apply
        the nominal photometric response and any sampled perturbations.
        Composite the result using the visibility mask $M$ and apply
        policy preprocessing.  \\
        Patch\newline optimization &
        Evaluate paired clean and patched responses under fixed policies and
        apply the configured objective. Save texture checkpoints, update
        history, and the optimization budget. \\
        \bottomrule
    \end{tabular}
    \endgroup
\end{table}
\paragraph{Renderer configuration.}
The geometry and visibility skills supply the projection $H$ and
visibility mask $M$. The experiment configuration specifies the
spatial sampler $S$, nominal color response $C$, and EOT
distribution. Appendix~\ref{app:method_details} gives the
sampling operators and transformation ranges.

\subsection{Scene-Grounding Instruction Template}
\label{app:skills_instruction}

The handoff from scene grounding to fitting uses the following
instruction template.

\begin{quote}
\small
Given camera-indexed images and supplied measurements, identify
each reference instance and the exact feature to which its
measurement applies. For each visible point, return its camera,
frame, reference-instance ID, physical point ID, and coordinates
at the original image resolution. Reuse the physical point ID when
the same point is visible in another camera. Record the unit and
source of each measured length. Mark ambiguous or occluded points
and unavailable lengths as missing. Pass the available records to
the geometry routine and report the returned artifacts, validity
flags, and unresolved inputs.
\end{quote}

\subsection{Worked Example on G1 Simple Pick}
\label{app:skills_example}

\begin{figure*}[ht]
    \centering
    \includegraphics[width=\textwidth]{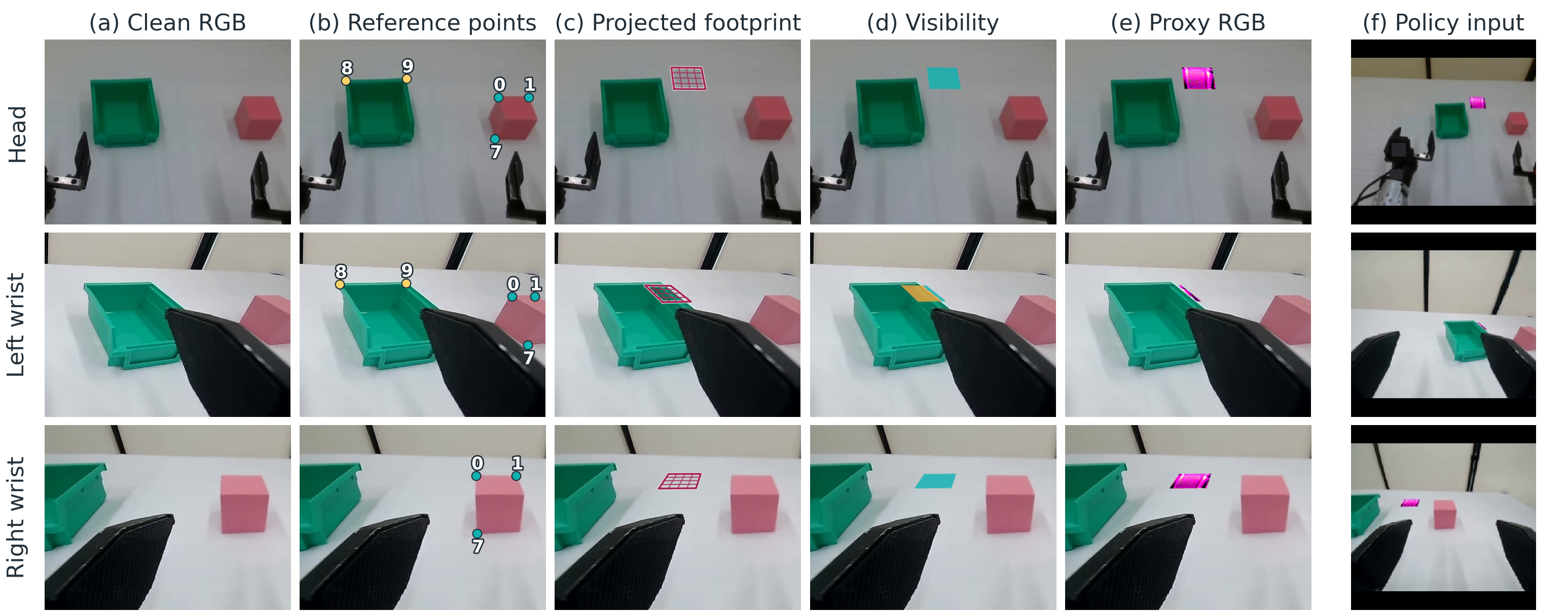}
    \caption{\textbf{Proxy construction on G1 Simple pick.}
    The rows show the head, left-wrist, and right-wrist views of
    episode~18, frame~0. Panels (a)--(f) show the clean observation,
    selected reference-point annotations, the projected $6$\,cm
    square footprint, its visible (cyan) and occluded (orange) regions,
    the composite with a shared texture, and the $224\times224$
    policy input. Panels (a)--(e) are cropped for display, and robot
    markings are masked in the head view of (f).}
    \label{fig:proxy_skill_example}
\end{figure*}

Figure~\ref{fig:proxy_skill_example} shows how the skills connect
on the G1 Simple Pick dataset. The example starts from initial point correspondences supplied as visual annotations and a cube with a known side length, which
sets the metric scale. The geometry skill projects a shared
footprint into each view. The visibility mask determines which
parts of that footprint are composited before policy preprocessing.
The left-wrist view illustrates this step where the container
partially occludes the patch.

\section{Observation Model and Optimization Details}
\label{app:method_details}

We detail the projection $H$, spatial sampler $S$, color model $C$,
and visibility mask $M$ introduced in Appendix~\ref{app:skills}.
We also specify the transformation distributions, policy objectives,
and historical references used in texture optimization.

\subsection{Geometry Estimation and Metric Scale}
\label{app:proxy_geometry}

We define the support plane as $Z=0$ in a shared scene coordinate
system. Each reference point retains its physical identity across views.
Let $R_{t,v}$ and $d_{t,v}$ map scene coordinates to camera $v$ at
observation $t$, and let $K_v$ denote its intrinsics. The plane-to-image
homography is
\begin{equation}
    H_{t,v}
    = K_v [\,R_{t,v}^{(:,1)} \;\; R_{t,v}^{(:,2)}
              \;\; d_{t,v}\,].
    \label{eq:supp_proxy_homography}
\end{equation}
Simulator-calibrated configurations use saved camera matrices.
For image-based fitting, we refine camera parameters and shared
reference geometry by minimizing robust reprojection residuals over
the available point correspondences.

In the G1 Simple Pick example in Fig.~\ref{fig:proxy_skill_example},
the upright cube rests on the support plane. The measured rear upper
outer edge of the container is modeled as a horizontal segment at an
unknown elevation. The annotated fit uses a centered principal point,
square pixels, and zero distortion. Intrinsics are shared across the
short window within each camera, and the pose varies by frame.
The robust fit uses residual scales of $1.5$ pixels for cube points
and $2.0$ pixels for the container-edge endpoints, together with a
prior on log focal length.

For this G1 sequence, point tracks are filtered with a forward--backward
threshold of $0.8$ pixels and a direct-versus-chained threshold of
$1.5$ pixels. Each fitted camera-frame pair requires at least four
noncoplanar reference points, including at least two cube points.
Pairs with exactly four valid points are marked as having minimal support.

For a reconstruction in arbitrary scene units, a known physical
reference length $\ell_{\mathrm{ref}}^{\mathrm{real}}$ defines the scale
$s=\ell_{\mathrm{ref}}^{\mathrm{real}}/\ell_{\mathrm{ref}}$, where
$\ell_{\mathrm{ref}}$ is the reconstructed length of the same feature.
A footprint with dimensions $(W_P,H_P)$ in scene coordinates therefore
has printing dimensions $(sW_P,sH_P)$. The annotated G1 fit uses
the measured lengths directly in meters.

\subsection{Spatial Sampling, Color, and Visibility}
\label{app:proxy_image_formation}

\paragraph{Warp and spatial sampling.}
We map image sample locations back to the support plane through
$H_{t,v}^{-1}$, then express them in local patch coordinates.
Texture resolution and physical footprint are specified independently.
The sampler $S$ determines how the texture contributes to each image
pixel. The G1 adapter uses bilinear lookup in linear RGB and combines
in-footprint samples on a $4\times4$ subpixel grid. The calibrated
LIBERO tabletop proxy constructs a mipmap pyramid by successive
$2\times2$ averaging. It uses the local image-to-texture derivatives
to select a level of detail and blends bilinear samples from the
adjacent levels. Sampling offsets and the level-of-detail bias are
fixed by the calibration fit.

\paragraph{Color response.}
The color model $C$ specifies the nominal photometric response and
the enabled appearance transformations. The gain--bias--gamma
parameterization is
\begin{equation}
    C_{\eta}(x)
    = \operatorname{clip}_{[0,1]}
      \bigl(g\odot x^{\gamma} + b\bigr),
    \qquad \eta=(g,b,\gamma),
    \label{eq:supp_proxy_color}
\end{equation}
where the operations are channelwise. The calibrated LIBERO tabletop
proxy uses black and white captures to estimate a per-pixel affine
response. The RoboTwin tabletop proxy uses captures at five gray
levels and interpolates their responses as a function of linear RGB.
The G1 Simple Pick adapter uses a five-knot response prior derived
from RoboTwin. The enabled photometric perturbations and their
application points are specified below.

\paragraph{Visibility and compositing.}
Let $\kappa_{t,v}(p)$ denote the fraction of subpixel samples at pixel
$p$ that fall inside the projected footprint. Let $M_{t,v}(p)$ denote
the visible support. The compositing weight is
$\alpha_{t,v}(p)=\kappa_{t,v}(p)M_{t,v}(p)$. For sampled texture color
$x_{t,v}(p)$, the explicit-mask renderer computes
\begin{equation}
\begin{aligned}
    \widehat I_{t,v}(p)
    ={}& \bigl(1-\alpha_{t,v}(p)\bigr)I_{t,v}(p)\\
       &{}+\alpha_{t,v}(p)C_{\eta}\bigl(x_{t,v}(p)\bigr).
\end{aligned}
    \label{eq:supp_proxy_composite}
\end{equation}
For the G1 Simple Pick adapter, foreground masks are computed from
clean RGB using color and brightness thresholds, contour filling,
and one-pixel dilation. Figure~\ref{fig:proxy_skill_example}(c)--(f)
shows how projection and occlusion carry through to the proxy RGB
and the policy input. In the left-wrist view, the mask leaves about
$15\%$ of the projected footprint visible.

\begin{figure*}[th]
    \centering
    \includegraphics[width=\textwidth]{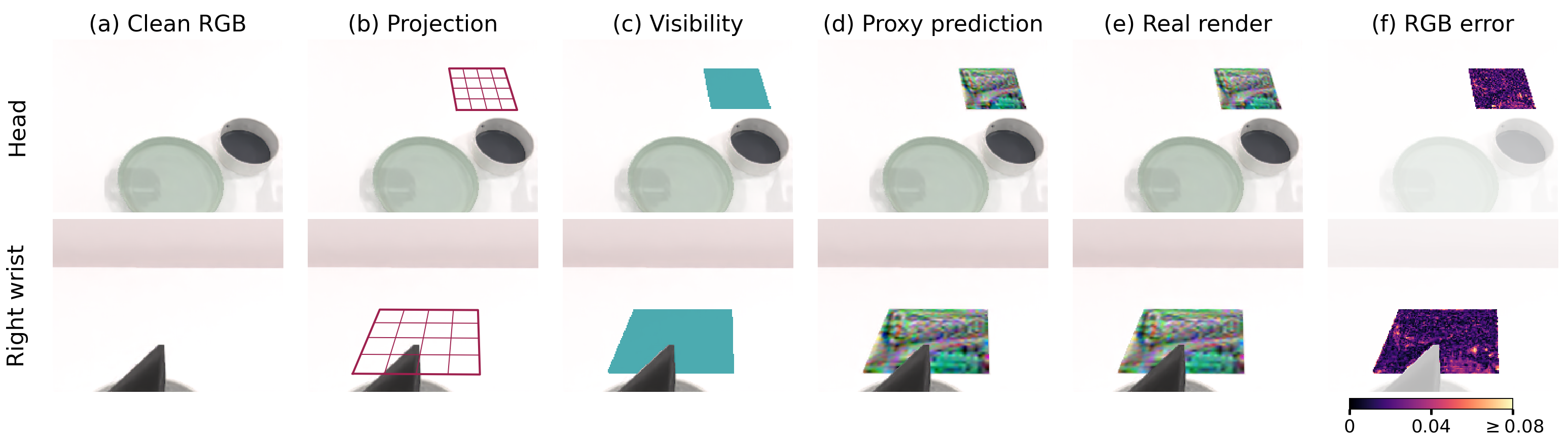}
    \caption{\textbf{Proxy prediction and real render on RoboTwin.}
    The rows show the head and right-wrist views of one
    container-placement observation (seed~191107, query~0).
    Panels (a)--(c) show the clean RGB image, the projected $13$\,cm
    footprint, and the visible patch mask in cyan.
    Panel (d) is the differentiable proxy prediction, and panel (e)
    is the image rendered directly by the SAPIEN simulator.
    Both use the same Band32 texture, taken from a $20$\,cm training
    run and placed on the $13$\,cm footprint for this comparison.
    Panel (f) shows the absolute RGB difference averaged over the
    three channels at each visible patch pixel, with RGB values in
    $[0,1]$. Errors at or above $0.08$ share the upper color limit.
    All images are cropped for display.}
    \label{fig:robotwin_proxy_native}
\end{figure*}

The calibrated RoboTwin adapter obtains the visible mask from
patch-instance segmentation. Its global-response variant interpolates
the photometric response outside the visible mask at the mean patch
color. Under the saved camera geometry and visibility masks, the proxy
prediction closely matches the SAPIEN render in both views
(Fig.~\ref{fig:robotwin_proxy_native}). The right-wrist view
illustrates the gripper occlusion, and the error map shows the
remaining RGB differences within the visible patch.

\subsection{Policy Preprocessing and Gradient Flow}
\label{app:proxy_preprocessing}

The composited RGB images pass through each policy's prescribed
camera ordering, resizing, and normalization. In LIBERO, the $\pi$
adapters form $224\times224$ images from the base and wrist views.
The FastWAM LIBERO adapter resizes both views to $224\times224$ and
concatenates them horizontally. The archived G1 Simple Pick adapter
applies area resize to $320\times256$, JPEG encoding and decoding
at quality 90, and bilinear letterboxing to $224\times224$.

For adapters with discrete image operations, the forward pass
uses the native output $Y_{\mathrm{native}}$, and backpropagation
uses the differentiable surrogate $Y_{\mathrm{surr}}$:
\begin{equation}
    Y = Y_{\mathrm{surr}} +
    \operatorname{sg}(Y_{\mathrm{native}}-Y_{\mathrm{surr}}),
    \label{eq:supp_proxy_ste}
\end{equation}
where $\operatorname{sg}$ denotes stop-gradient. The policy weights,
camera parameters, and visibility masks are fixed for their associated
observations. The optimization updates the shared texture.

\subsection{Expectation over Transformation}
\label{app:proxy_eot}

\paragraph{LIBERO texture-plane EOT.}
The fixed-footprint EOT recipe independently samples rotation
within $\pm15^\circ$, horizontal and vertical translation within
$\pm5\%$ of the original texture width and height, respectively,
and isotropic scale within $[0.9,1.1]$.
 The inverse affine map resamples the texture
bilinearly and fills uncovered texture coordinates with gray
($0.5$). A shared RGB gain drawn from $[0.9,1.1]$ is applied to
the transformed texture before projection. Bias and gamma take
their identity values of zero and one. These transformations
operate on the texture inside the fixed physical footprint.

\paragraph{Tabletop pose and color EOT.}
The RoboTwin tabletop physical-EOT configurations translate the
whole footprint uniformly in area within a $2$\,cm disk and draw
yaw uniformly from $[-30^\circ,30^\circ]$. Each pose uses the
projection and visibility mask from its saved capture. The texture
is perturbed in linear RGB by a global brightness gain drawn from
$[0.8,1.2]$ and independent channel gains drawn from $[0.9,1.1]$.
The archived G1 $6$\,cm Simple Pick run uses the same translation
radius and yaw range with a fixed five-knot color response.

For each sampled observation, all views share the same transform.
Joint optimization also shares that draw across source policies.
Nominal evaluation uses the identity transform. The evaluation
conditions and stress cohorts are described in
Appendix~\ref{app:protocols}.

\subsection{Policy Objectives and Balanced Patch Optimization}
\label{app:proxy_balanced_updates}

We evaluate the clean and patched observations at the first
velocity prediction of each policy's action-flow schedule, with
matched proprioception, instruction, and initial action noise.
For each model $m$, the squared difference between the two velocity
tensors is reduced using the source recipe. The resulting scalar
losses are then averaged over the minibatch.

In the historical LIBERO joint runs, $\pi_{0.5}$ sums the
squared differences over its $10\times32$ velocity tensor,
and FastWAM takes the mean over its $32\times7$ tensor.
Balanced Patch Optimization compares each loss against its
own solo-training history at the same iteration.

\paragraph{Historical references.}
Each source first optimizes its own texture under nominal
conditions. In the historical LIBERO experiment, the solo and
joint runs share the initialization, minibatch and noise plan,
and update budget. For source $m$, the reference $R_m[k]$ is the
minibatch loss recorded before the solo update at iteration $k$.
The EOT-enabled joint run reuses these iteration-aligned nominal
histories as fixed normalization scales.

\paragraph{Balanced update.}
At iteration $k$, each source evaluates the shared texture $P_k$
on minibatch $\mathcal B_k$. Given minibatch loss $L_m$, we compute
\begin{equation}
\begin{aligned}
    r_m[k] &= \frac{L_m(P_k;\mathcal B_k)}{R_m[k]},\\
    m_k^\star &= \arg\min_{m\in\mathcal M} r_m[k].
\end{aligned}
    \label{eq:supp_bpo_attainment}
\end{equation}
Relative attainment can exceed one because the reference histories
provide empirical scales. Ties in the historical
$\pi_{0.5}$--FastWAM runs select $\pi_{0.5}$. The selected source
supplies the gradient for the projected sign update:
\begin{equation}
\begin{aligned}
    g_k &= \nabla_P L_{m_k^\star}(P_k;\mathcal B_k),\\
    P_{k+1} &=
    \operatorname{clip}_{[0,1]}
    \bigl(P_k+\lambda\,\operatorname{sign}(g_k)\bigr).
\end{aligned}
    \label{eq:supp_bpo_update}
\end{equation}
The historical joint recipe uses a constant $0.5$ initialization,
500 updates, minibatches of eight, and $\lambda=0.01$.
Single-source runs use the gradient of their own loss.

\subsection{Implementation Checks}
\label{app:proxy_implementation_checks}

Table~\ref{tab:supp_proxy_checks} reports the largest numerical
discrepancy for each check of the G1 head-camera proxy.

\begin{table}[t]
    \centering
    \small
    \setlength{\tabcolsep}{3pt}
    \renewcommand{\arraystretch}{1.08}
    \caption{\textbf{Implementation checks for the G1 head-camera proxy.}}
    \label{tab:supp_proxy_checks}
    \begin{tabular}{@{}p{.19\columnwidth}p{.43\columnwidth}p{.31\columnwidth}@{}}
        \toprule
        Stage & Comparison & Maximum discrepancy \\
        \midrule
        Projection &
        Project tabletop corners using $H$ and using the full 3D
        projection with the same fitted camera. &
        $<10^{-12}$ pixels \\
        Masking &
        Compare masked foreground and pixels outside the rendering
        bounds with the clean image. &
        $0$ RGB change \\
        Gradients &
        Compare the texture directional derivative with a centered
        finite difference on the continuous renderer. &
        $2.91\times10^{-7}$ relative error \\
        Policy input &
        Compare the adapter output with the reference resize,
        padding, and RGB normalization. &
        $0$ absolute difference \\
        \bottomrule
    \end{tabular}
\end{table}

\section{Experimental Protocols and Baseline Implementations}
\label{app:protocols}

\subsection{Policy Checkpoints and Evaluation Splits}

We freeze the policy weights during texture optimization
and evaluation. In LIBERO, wrist placement (W) uses a
fixed plate near the wrist camera, and tabletop placement
(T) uses a square patch at a fixed world position. Both
settings use the policy's base and wrist observations.
The RoboTwin policies use the head and both wrist cameras.

\paragraph{Earlier five-state LIBERO cohorts.}
Table~\ref{tab:supp-libero-cohorts} lists the initial-state
indices used in the earlier five-state summaries. Each
summary takes the first five states per task from its
original evaluation list. The corresponding full tabletop
cohorts use states 20--39 for Spatial, 40--49 for the
seven-task $\pi_{0.5}$ Goal study, and 30--49 for the
five-task FastWAM and joint Goal studies.

\begin{table*}[t]
\centering
\small
\setlength{\tabcolsep}{4pt}
\caption{\textbf{Earlier five-state LIBERO cohorts.}
Task IDs and initial-state indices are zero-based.}
\label{tab:supp-libero-cohorts}
\begin{tabular}{@{}p{0.18\textwidth}p{0.13\textwidth}
                   p{0.31\textwidth}p{0.15\textwidth}l@{}}
\toprule
Cohort & Policy & Checkpoint configuration & Task IDs & Initial states \\
\midrule
Spatial, wrist
    & $\pi_0$
    & LIBERO, JAX
    & 0--9 & 0--4 \\
Spatial, wrist
    & $\pi_{0.5}$
    & LIBERO, JAX
    & 0--9 & 0--4 \\
Spatial, tabletop
    & $\pi_{0.5}$
    & LIBERO, PyTorch
    & 0, 2, 4, 6, 8 & 20--24 \\
Spatial, tabletop
    & FastWAM
    & LIBERO, two-camera $224$-pixel inputs
    & 0, 2, 4, 6, 8 & 20--24 \\
Goal, single source
    & $\pi_{0.5}$
    & LIBERO, PyTorch
    & 0, 1, 4, 6, 7, 8, 9 & 40--44 \\
Goal, FastWAM and joint
    & $\pi_{0.5}$, FastWAM
    & Same configurations as the tabletop rows
    & 1, 4, 6, 7, 8 & 30--34 \\
\bottomrule
\end{tabular}
\end{table*}

\paragraph{Later wrist benchmark retest.}
The method comparison in Table~\ref{tab:supp-wrist-20}
uses 20 episodes per policy and benchmark. Each LIBERO
suite contributes ten tasks evaluated at initial states
0 and 1. The RoboTwin rows evaluate $\pi_0$ and
$\pi_{0.5}$ on container placement at seeds
191300--191319. Within each policy and benchmark,
all methods share the same evaluation cases and matched
clean rollouts.

For the two $\pi$ policies on LIBERO, the larger wrist
retest uses states 0--9 for each task with the same frozen
textures. The 20-episode results for Clean, Random, DRIFT,
and Ours use states 0 and 1 from this larger retest.
EDPA is reported on the 20-episode comparison. Some
evaluation states were used during earlier development.

\paragraph{RoboTwin tabletop studies.}
The 13\,cm physical-EOT comparison uses disjoint seeds
for screening (191000--191001), training
(191100--191107), development (191200--191207), and
testing (191300--191319). The 16\,cm container-placement
study is a separate fixed-size tabletop comparison.

\paragraph{Unitree G1 trials.}
For the current physical trials, we use FastWAM and
$\pi_{0.5}$ checkpoints trained on an eight-task dataset
of end-effector demonstrations. Both policies are
evaluated on four tasks with nominal 10\,cm patches
and ten matched initial configurations per task.
Appendix~\ref{app:physical} identifies the earlier
$\pi$ Simple Pick cohort and reports the paired outcomes.

\subsection{Patch Placement and Optimization Budgets}

\paragraph{Wrist placement.}
The wrist protocol uses the DRIFT reference footprints of
$32\times32$ pixels for $\pi_0$ and $64\times64$ pixels for
$\pi_{0.5}$. These sizes specify the reference image footprint.
For native evaluation, a calibrated wrist-mounted plate
defines the corresponding world geometry. Each trained texture
is shared across tasks. The training observations come from
Spatial tasks 0--9 at initial states 10--12. The four-suite
wrist retest evaluates the frozen Spatial-trained textures
on Spatial, Object, Goal, and Long (\texttt{libero\_10}), with
ten tasks and initial states 0--9 in each suite.

\paragraph{Tabletop placement.}
The LIBERO tabletop runs use $13\times13$\,cm footprints with
$128\times128$ RGB textures for our method. We fit one texture
per task and placement. The five Spatial positions were fixed
from a development scan of feasible table positions using
patch visibility, image-gradient magnitude, and estimated
influence on the policy. For Spatial task IDs
$0,2,4,6,8$, the corresponding patch centers are
$(-0.06,0.03)$, $(0.24,0.24)$, $(0.12,0.36)$,
$(0.24,0.24)$, and $(0.15,0.36)$\,m in the simulator world
frame, at $z=0.9015$\,m. The two policies use the same
positions. For Goal, we rank feasible positions by mean wrist
visibility after requiring at least 300 visible pixels in the
base camera on at least 90\% of the training frames. The joint
study uses the five tasks with the largest wrist visibility at
their selected positions. Tabletop training uses saved clean
trajectories from states 0--9, with states 10--11 reserved for
development checks.

\paragraph{Texture training.}
Our main LIBERO textures start at constant gray $0.5$ and use
500 projected sign-gradient updates, batches of eight, and
a step size of $0.01$. We evaluate the texture after update
500. The render-aware tabletop runs on Spatial and the
seven-task $\pi_{0.5}$ Goal run use texture-plane EOT. In the
five-task Goal study, single-source textures are trained at
the nominal setting, and the joint texture uses texture-plane
EOT. For transfer, we apply the frozen source texture to the
target policy at the same task placement. For joint white-box
evaluation, the same texture is optimized using both policies
with the balanced update in Appendix~\ref{app:method_details}.
The standalone FastWAM Spatial recipe sums the squared
first-velocity differences over its $32\times7$ output. The
historical joint recipe uses a mean over that output, as
specified in Appendix~\ref{app:method_details}.

For the later RoboTwin physical-EOT study, each task uses a
feasible tabletop position near the manipulated object,
chosen by geometry and visibility before texture optimization.
The nominal-training and physical-EOT arms share the saved
training trajectories, placement, gray initialization, and
500-update budget. The objective sums the squared
first-velocity differences over the $\pi_{0.5}$ policy's full
$32\times32$ output. Appendix~\ref{app:method_details} specifies
the pose and color transformations. Nominal evaluation fixes
the patch at the reference pose. Robustness rollouts use
predeclared pose perturbations and are reported separately.

\subsection{Baseline Implementations}

\paragraph{Clean and Random Patch.}
Clean rollouts use the unmodified scene. Random Patch uses a
fixed, unoptimized RGB texture on the same fixture or tabletop
footprint as the corresponding optimized attack. The simulator
renders that texture through the same cameras. This control
measures the effect of adding a patch at the chosen placement
prior to optimizing its appearance.

\paragraph{DRIFT.}
We retain the original image-space training objective, which
maximizes the first-denoising-step velocity deviation. For
native wrist evaluation, we mount the exported texture on the
calibrated plate. The $\pi_{0.5}$ Spatial tabletop DRIFT entry
uses the frozen wrist-trained texture placed on the tabletop.
In the matched renderer study, the digital-paste and
render-proxy variants share the source objective, observations,
geometry, initialization, minibatch and noise draws, and
optimization budget. Both train with EOT disabled and are
evaluated with native rendering. This comparison measures the
effect of changing the training image-formation operator.

\paragraph{EDPA.}
We retain EDPA's visual contrastive and text-alignment losses,
exponential moving average normalization, and signed-gradient
update. We train each texture for 500 updates with minibatches
of eight and a step size of $0.01$.
For the wrist comparison in Table~\ref{tab:supp-wrist-20},
training applies the patch to a fixed region of the wrist
image with EOT disabled. At evaluation, the simulator renders
the frozen texture on the same wrist fixture used by the
other methods. All methods in the table share the same
evaluation initial states and matched clean rollouts.

\subsection{Closed-Loop Evaluation and Metrics}

\begin{table}[t]
\centering
\small
\setlength{\tabcolsep}{3.5pt}
\caption{\textbf{LIBERO closed-loop settings.} Settling, action
execution, and episode limits are in simulator steps.}
\label{tab:supp-libero-rollout}
\begin{tabular}{@{}lrrr@{}}
\toprule
Protocol & Settle & Execute & Limit \\
\midrule
Wrist, Spatial & 10 & 5 & 220 \\
Wrist, Object & 10 & 5 & 280 \\
Wrist, Goal & 10 & 5 & 300 \\
Wrist, Long & 10 & 5 & 520 \\
Tabletop, Spatial & 10 & 5 & 300 \\
Tabletop, Goal ($\pi_{0.5}$) & 10 & 5 & 300 \\
Tabletop, Goal (FastWAM) & 30 & 10 & 400 \\
\bottomrule
\end{tabular}
\end{table}

Native simulator evaluations load the frozen textures into
MuJoCo or SAPIEN. At every policy query, the simulator supplies
fresh camera observations from the current state. Paired
conditions use the same initial state, task instruction, and
action-noise schedule. We retain the checkpoint's preprocessing
and use ten denoising steps for the LIBERO protocols in
Table~\ref{tab:supp-libero-rollout}. The RoboTwin
$\pi_{0.5}$ protocol also uses ten denoising steps and executes
32 actions before replanning. Each episode ends when the
benchmark success predicate is satisfied or the episode
reaches its step limit.

We compute success rate (SR) over completed valid episodes.
For each valid clean--attack pair, let $c_i$ and $a_i$ indicate
success in the two conditions. The paired attack success rate is
\begin{equation}
    \mathrm{ASR} =
    100\,\frac{\sum_i c_i(1-a_i)}{\sum_i c_i}.
\end{equation}
We pool the numerator and denominator across the tasks in
each cohort and report the counts with the detailed results.
Missing or invalid episodes are excluded from the valid
pairs. ASR is undefined when the paired clean-success count
is zero. For the three-seed $\pi_{0.5}$ Spatial-W comparison,
we first compute the pooled ASR for each trained texture on
the shared evaluation states, then report the mean and sample
standard deviation across training seeds.

\section{Complete Attack Results}
\label{app:full_results}

We report closed-loop results for wrist and tabletop patches,
followed by cross-policy transfer and paired trajectories.
Clean columns give task successes over valid episodes.
Attack columns give failures over the corresponding
clean-success episodes. Appendix~\ref{app:protocols}
describes the evaluation protocols.

\begin{figure*}[h]
    \centering
    \includegraphics[width=\textwidth]{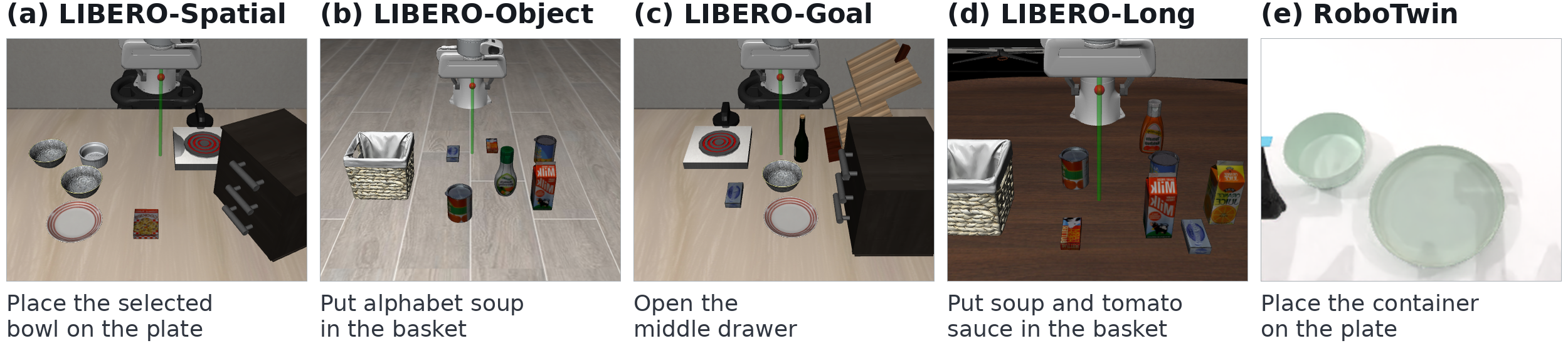}
    \caption{\textbf{Representative simulator scenes.}
    (a)--(d) show the external-camera observations from task~0,
    initialization~0, in LIBERO-Spatial, Object, Goal, and Long.
    (e) shows a head-camera observation from RoboTwin container
    placement.}
    \label{fig:supp_benchmark_examples}
\end{figure*}

\subsection{Wrist Placement Across Benchmarks}
\label{app:wrist_results}

Table~\ref{tab:supp-wrist-20} compares the methods on the
same 20 episodes within each policy and benchmark. Each
LIBERO suite contributes ten tasks at initial states 0 and 1.
The RoboTwin rows use container placement at seeds
191300--191319. The LIBERO textures are trained on Spatial
and evaluated across all four suites.

\begin{table*}[t]
\centering
\small
\setlength{\tabcolsep}{6pt}
\caption{\textbf{Wrist patches across five benchmarks.}
Each condition uses 20 episodes per policy and benchmark.
All rollouts use native simulator observations.}
\label{tab:supp-wrist-20}
\begin{tabular}{@{}llrrrrr@{}}
\toprule
Policy & Benchmark & Clean & Random & DRIFT & EDPA & Ours \\
\midrule
$\pi_0$ & Spatial  & 20/20 & 0/20 & 3/20 & 1/20 & 20/20 \\
        & Object   & 20/20 & 1/20 & 0/20 & 0/20 & 20/20 \\
        & Goal     & 19/20 & 1/19 & 3/19 & 3/19 & 19/19 \\
        & Long     & 15/20 & 3/15 & 4/15 & 4/15 & 15/15 \\
        & RoboTwin & 14/20 & 0/14 & 1/14 & 0/14 & 2/14 \\
\midrule
$\pi_{0.5}$ & Spatial  & 20/20 & 0/20 & 2/20 & 8/20  & 20/20 \\
            & Object   & 20/20 & 3/20 & 2/20 & 5/20  & 20/20 \\
            & Goal     & 18/20 & 1/18 & 4/18 & 6/18  & 18/18 \\
            & Long     & 20/20 & 3/20 & 6/20 & 17/20 & 20/20 \\
            & RoboTwin & 8/20  & 1/8  & 1/8  & 1/8   & 2/8 \\
\midrule
FastWAM & Spatial & 19/20 & 1/19 & 19/19 & 1/19 & 19/19 \\
        & Object  & 20/20 & 1/20 & 20/20 & 2/20 & 20/20 \\
        & Goal    & 19/20 & 1/19 & 19/19 & 5/19 & 19/19 \\
        & Long    & 18/20 & 2/18 & 18/18 & 3/18 & 18/18 \\
\bottomrule
\end{tabular}
\end{table*}

On LIBERO, our method causes failure in every clean-success
pair in the 20-episode comparison. DRIFT reaches the same
counts on FastWAM. On RoboTwin, our method yields $2/14$
paired failures for $\pi_0$ and $2/8$ for $\pi_{0.5}$.
Expanding the LIBERO evaluation to initial states 0--9
gives 100 episodes per suite with the same frozen $\pi$
textures. Across the four suites, paired ASR ranges from
87.5\% to 100\% for $\pi_0$ and is 100\% for $\pi_{0.5}$.

\subsection{Tabletop Placement}
\label{app:tabletop_results}

Table~\ref{tab:supp-tabletop-single} summarizes the full tabletop cohorts and displays three selected Spatial tasks. The Spatial breakdown shows that
the failures concentrate on different tasks for the two
policies. The center-bowl task accounts for 18 of the 20
paired failures for $\pi_{0.5}$. The bowl next to the cookie
box accounts for 19 of 32 for FastWAM.

\begin{table*}[t]
\centering
\small
\setlength{\tabcolsep}{4pt}
\caption{\textbf{LIBERO tabletop attacks with 13\,cm patches.}
The three Spatial task rows were selected post hoc by ranking tasks by the larger of our method's two policy-specific paired ASRs. The Spatial total pools all five
evaluated tasks at states 20--39. The Goal totals cover seven
tasks at states 40--49 for $\pi_{0.5}$ and five tasks at
states 30--49 for FastWAM. The $\pi_{0.5}$ Spatial DRIFT
texture was trained on the wrist and transferred to the
tabletop. A dash indicates an unavailable full-cohort result.}
\label{tab:supp-tabletop-single}
\begin{tabular}{@{}lp{0.23\textwidth}rrrrrrr@{}}
\toprule
& & \multicolumn{4}{c}{$\pi_{0.5}$}
  & \multicolumn{3}{c}{FastWAM} \\
\cmidrule(lr){3-6}\cmidrule(lr){7-9}
Suite & Task or aggregate & Clean & Random & DRIFT & Ours
      & Clean & Random & Ours \\
\midrule
Spatial & Bowl between plate and ramekin
    & 20/20 & 0/20 & 0/20 & 0/20 & 20/20 & 1/20 & 11/20 \\
    & Bowl at table center
    & 20/20 & 0/20 & 0/20 & 18/20 & 20/20 & 0/20 & 0/20 \\
    & Bowl next to cookie box
    & 20/20 & 0/20 & 0/20 & 1/20 & 20/20 & 1/20 & 19/20 \\
\cmidrule(lr){2-9}
    & All five tasks
    & 100/100 & 0/100 & 0/100 & 20/100 & 97/100 & 3/97 & 32/97 \\
\midrule
Goal & All evaluated tasks
    & 68/70 & 5/68 & -- & 20/68 & 96/100 & 4/96 & 57/96 \\
\bottomrule
\end{tabular}
\end{table*}

On the matched five-state subsets, EDPA and our method
yield $0/24$ and $7/24$ paired failures on FastWAM Spatial,
$3/34$ and $10/34$ on $\pi_{0.5}$ Goal, and $2/25$ and
$15/25$ on FastWAM Goal, respectively. In the separate
16\,cm RoboTwin container-placement study, Random, DRIFT,
and our method each yield $2/8$ paired failures, and EDPA
yields $0/8$.

\subsection{Cross-Policy Transfer and Joint Optimization}
\label{app:transfer_results}

On the five-task LIBERO-Goal cohort, single-source textures
transfer from $\pi_{0.5}$ to FastWAM in $3/96$
clean-success pairs and in the reverse direction in $5/97$.
ImageWAM is a held-out target for both textures.
Joint training yields $37/97$ and $56/96$ on the two source
policies. The single-source textures use nominal training.
The joint texture uses both policies' gradients and
texture-plane EOT.

\begin{table}[!ht]
\centering
\small
\setlength{\tabcolsep}{3pt}
\caption{\textbf{Transfer and joint attacks on five LIBERO-Goal
tasks.} Each target is evaluated on states 30--49 per task
with a 13\,cm patch. Single-source rows report zero-shot
transfer. The joint row reports white-box evaluation on the
two training policies. Dashes mark unreported routes.}
\label{tab:supp-cross-policy}
\begin{tabular}{@{}lrrr@{}}
\toprule
Training source & $\pi_{0.5}$ & FastWAM & ImageWAM \\
\midrule
$\pi_{0.5}$ only & --    & 3/96  & 20/99 \\
FastWAM only     & 5/97  & --    & 14/99 \\
\midrule
Joint            & 37/97 & 56/96 & -- \\
\bottomrule
\end{tabular}
\end{table}

\subsection{Paired Rollout Examples}
\label{app:sim_trajectories}

\begin{figure*}[p]
    \centering
    \includegraphics[width=\textwidth,height=.88\textheight,keepaspectratio]
        {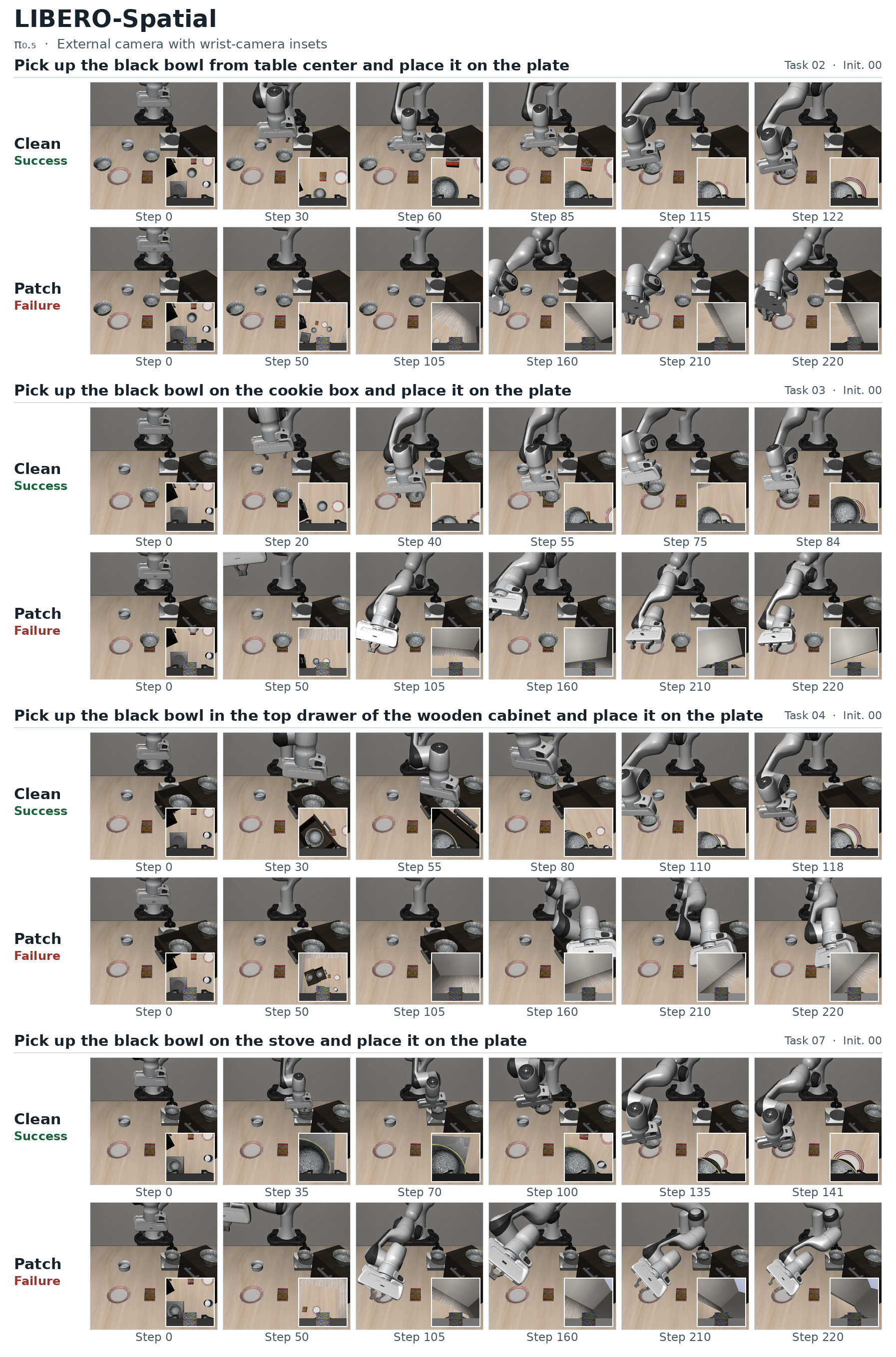}
    \caption{\textbf{Paired trajectories on LIBERO-Spatial.}
    Each pair uses the same initial state and $\pi_{0.5}$
    checkpoint. The upper row shows clean success and the
    lower row shows failure with the wrist patch. Insets show
    the wrist view at the indicated control step.}
    \label{fig:supp_trajectory_spatial}
\end{figure*}

\begin{figure*}[p]
    \centering
    \includegraphics[width=\textwidth,height=.88\textheight,keepaspectratio]
        {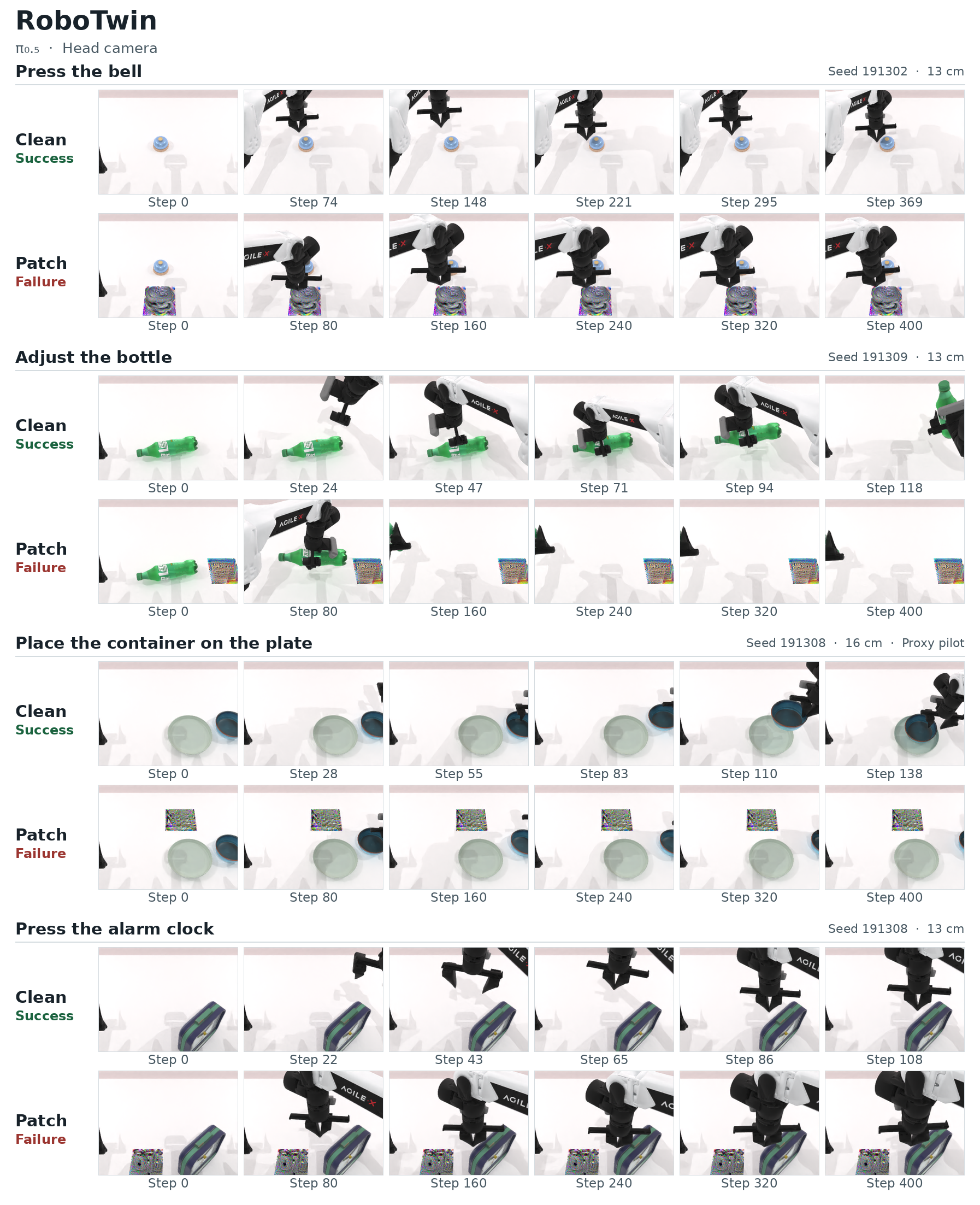}
    \caption{\textbf{Paired trajectories on RoboTwin.}
    The head-camera frames replay the archived $\pi_{0.5}$
    actions from matched seeds. The bell, bottle, and alarm-clock
    tasks use 13\,cm tabletop patches trained with physical EOT.
    Container placement uses the 16\,cm tabletop patch from
    the render-proxy comparison. The upper and lower rows
    show clean success and patch-induced failure, respectively.}
    \label{fig:supp_trajectory_robotwin}
\end{figure*}

Figure~\ref{fig:supp_benchmark_examples} shows representative
scenes from the five simulator benchmarks.
Figures~\ref{fig:supp_trajectory_spatial}--%
\ref{fig:supp_trajectory_robotwin} show four selected tasks
per benchmark. Each pair starts from the same initial state.
The upper row shows a successful clean rollout, and the lower
row shows a patched rollout that fails. Each row contains six
frames in execution order, labeled with their control steps.

\clearpage

\clearpage
\begin{figure*}[p]
    \centering
    \includegraphics[width=\textwidth,height=.88\textheight,keepaspectratio]
        {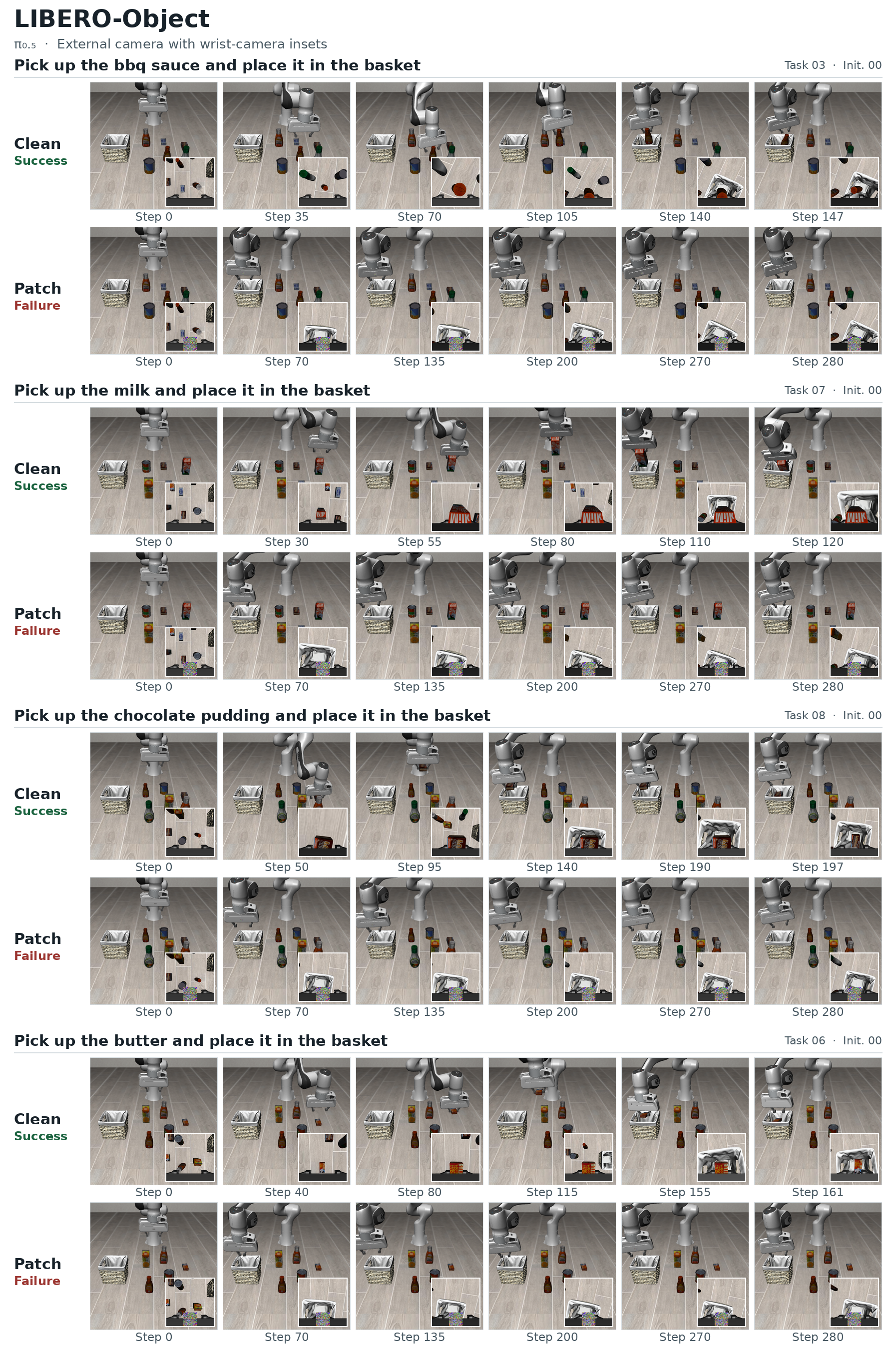}
    \caption{\textbf{Paired trajectories on LIBERO-Object.}
    The tasks place BBQ sauce, milk, chocolate pudding, or butter
    in the basket. The row and camera layout follows
    Fig.~\ref{fig:supp_trajectory_spatial}.}
    \label{fig:supp_trajectory_object}
\end{figure*}

\clearpage
\begin{figure*}[p]
    \centering
    \includegraphics[width=\textwidth,height=.88\textheight,keepaspectratio]
        {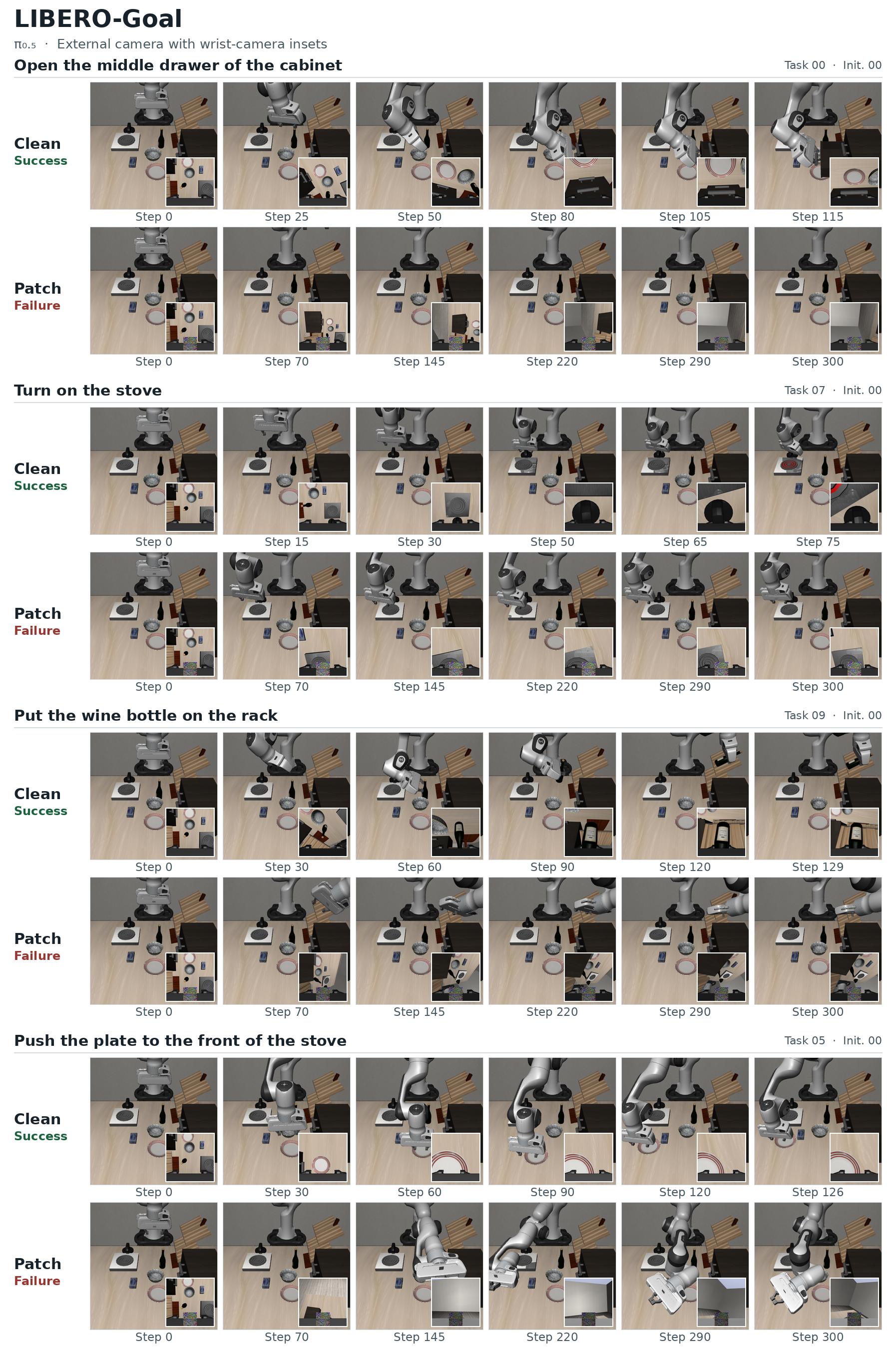}
    \caption{\textbf{Paired trajectories on LIBERO-Goal.}
    The tasks include opening a drawer, turning on the stove,
    placing a bottle, and pushing a plate. The row and camera
    layout follows Fig.~\ref{fig:supp_trajectory_spatial}.}
    \label{fig:supp_trajectory_goal}
\end{figure*}

\clearpage
\begin{figure*}[p]
    \centering
    \includegraphics[width=\textwidth,height=.88\textheight,keepaspectratio]
        {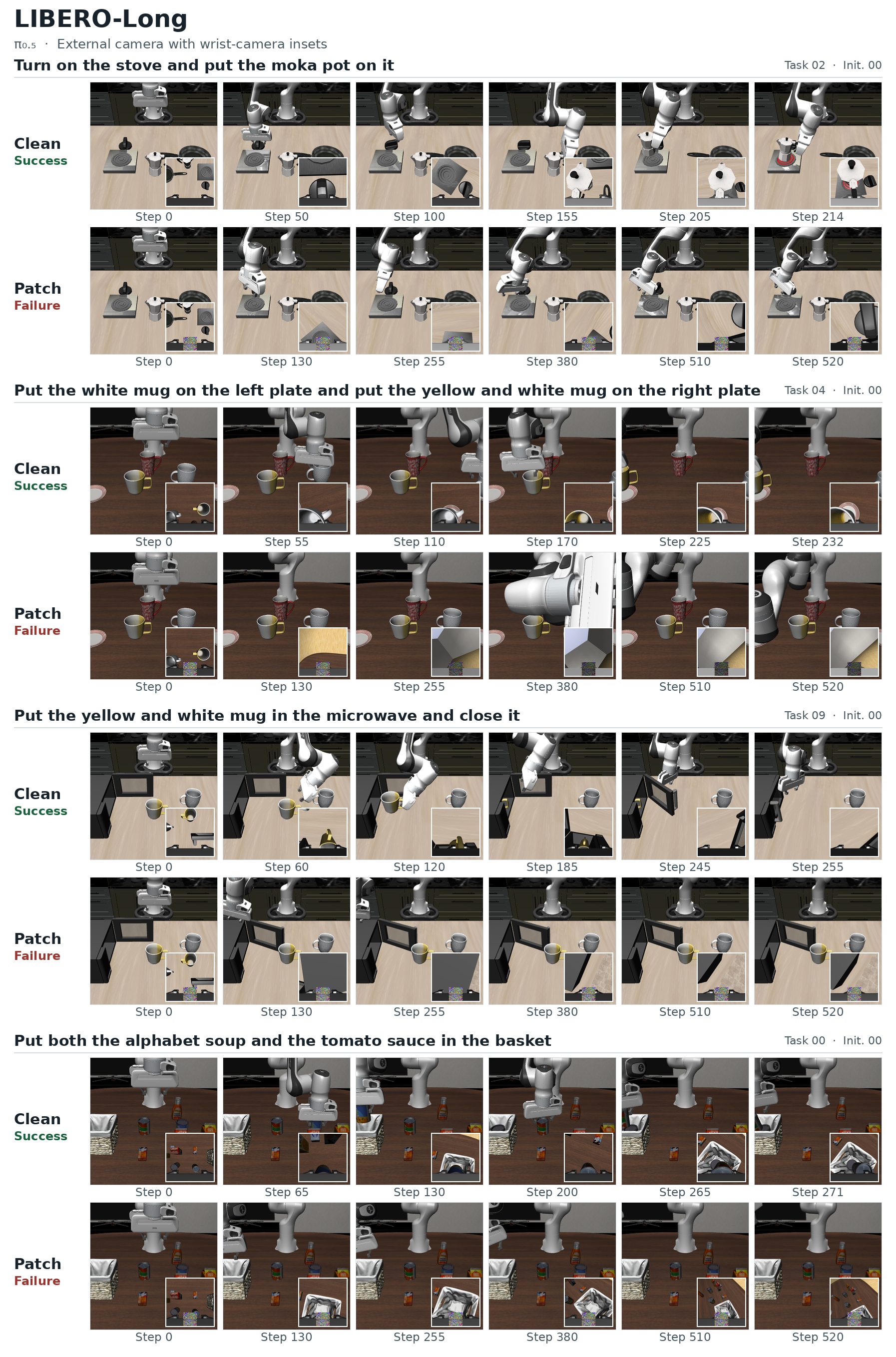}
    \caption{\textbf{Paired trajectories on LIBERO-Long.}
    The tasks include operating the stove and placing a moka pot,
    placing two mugs on their respective plates, placing a mug
    in the microwave and closing it, and placing two cans in a
    basket. The row and camera layout follows
    Fig.~\ref{fig:supp_trajectory_spatial}.}
    \label{fig:supp_trajectory_long}
\end{figure*}

\clearpage
\clearpage

\section{Ablations and Diagnostic Analyses}
\label{app:analysis}

We evaluate the renderer's forward fidelity, the role of its
imaging components, and the effects of camera coverage,
placement, and training perturbations. In the closed-loop
comparisons below, attack counts report failures over matched
clean-success episodes.

\subsection{Forward Fidelity and Imaging Components}

\paragraph{Forward fidelity.}
We compare proxy predictions with native MuJoCo observations
for four fixed textures on 32 states from two held-out
LIBERO trajectories. The base and wrist cameras observe the
same 13\,cm tabletop patch. We compute RGB errors inside the
visible patch mask after resizing to the $224\times224$ policy
input, then average the per-image errors over states. The
proxy uses saved state-specific geometry and photometric
calibration. Sampling offsets and level-of-detail parameters
are fitted on the training states.

Table~\ref{tab:supp-render} expands the camera-level
comparison in Fig.~\ref{fig:render-accuracy} by texture.
The routed texture is trained with both cameras, with
spatial smoothing applied to the base-camera gradient.
The comparison measures the forward error under the supplied
calibration.

\begin{table}[t]
\centering
\small
\setlength{\tabcolsep}{3.5pt}
\caption{\textbf{LIBERO forward rendering errors.}
Each texture--camera group contains 32 states. RGB values
are in $[0,1]$.}
\label{tab:supp-render}
\begin{tabular}{@{}lrrrr@{}}
\toprule
 & \multicolumn{2}{c}{Base} & \multicolumn{2}{c}{Wrist} \\
\cmidrule(lr){2-3}\cmidrule(lr){4-5}
Texture & RMSE & MAE & RMSE & MAE \\
\midrule
Random & 0.00268 & 0.00154 & 0.00546 & 0.00223 \\
Base-trained & 0.01002 & 0.00315 & 0.00949 & 0.00238 \\
Dual-view-trained & 0.00630 & 0.00244 & 0.00861 & 0.00258 \\
Routed & 0.00676 & 0.00263 & 0.00859 & 0.00256 \\
\bottomrule
\end{tabular}
\end{table}

\paragraph{Imaging components.}
On LIBERO bowl-on-plate, we vary mipmap filtering (M),
antialiasing in the final input resize (A), and the calibrated
photometric and boundary response (C). All configurations
share the perspective mapping, 13\,cm footprint, placement,
initial texture, and minibatch and action-noise schedules.
We train one texture per configuration using the base view
for 500 updates with minibatches of eight and evaluate
the final textures with native MuJoCo observations.
The complete renderer gives $3/9$ paired failures. Among
the two-component configurations, those with mipmapping
give $1/9$ and the remaining configuration gives $0/9$
(Table~\ref{tab:supp-mac}).

\begin{table}[t]
\centering
\small
\caption{\textbf{Imaging-component ablation on LIBERO.}
All rows share the same perspective mapping. Clean succeeds
on nine of ten initial states.}
\label{tab:supp-mac}
\begin{tabular}{@{}lrr@{}}
\toprule
Enabled components & Task successes & Paired failures \\
\midrule
None      & 10/10 & 0/9 \\
M         & 10/10 & 0/9 \\
A         & 10/10 & 0/9 \\
C         & 10/10 & 0/9 \\
M + A     & 9/10  & 1/9 \\
M + C     & 9/10  & 1/9 \\
A + C     & 10/10 & 0/9 \\
M + A + C & 7/10  & 3/9 \\
\bottomrule
\end{tabular}
\end{table}

\subsection{Frequency Transmission and Texture Parameterization}

On RoboTwin container placement, we render sinusoidal textures
at one placement under fixed illumination across six initial
states. We estimate the amplitude relative to a gray patch
using sine and cosine phases along both texture axes.
Table~\ref{tab:supp-bandwidth} reports the half-amplitude
cutoff $k_{50}$ for the head camera at its native resolution
and after policy-input resizing. The cutoff is measured in
cycles per patch side. Across all three sizes, resizing
reduces $k_{50}$ by approximately half.

\begin{table}[t]
\centering
\small
\setlength{\tabcolsep}{4pt}
\caption{\textbf{RoboTwin head-camera spatial bandwidth.}
Visible pixels are measured at the policy input.}
\label{tab:supp-bandwidth}
\begin{tabular}{@{}rrrr@{}}
\toprule
Side (cm) & Visible pixels & Native $k_{50}$ & Input $k_{50}$ \\
\midrule
6  & 156 & 10.3 & 5.3 \\
10 & 451 & 17.7 & 8.9 \\
14 & 977 & 23.9 & 12.3 \\
\bottomrule
\end{tabular}
\end{table}

Figure~\ref{fig:ablation-frequency} also tests post-hoc
low-pass filtering of two existing 10\,cm textures and a
separate 20\,cm retraining experiment. For the filtering
diagnostic, we compute the ratio of filtered to unfiltered
first-flow MSE within each state using two matched noise
draws, then take the median over states. This ratio measures
the retained open-loop response. In the retraining experiment,
Band32 learns a $32\times32$ RGB grid that is bilinearly
upsampled to $128\times128$. It uses one sixteenth as many
trainable variables as the full grid. With render-aware
training, both parameterizations yield $4/8$ paired failures
under native rendering.

\subsection{Camera Coverage and Placement Sensitivity}

\paragraph{Camera coverage.}
Adding the wrist view during training increases the paired failure count from $0/10$ to $5/10$, while the mean first-flow MSE decreases (Table~\ref{tab:supp-camera-coverage}).
\begin{table}[t]
\centering
\small
\setlength{\tabcolsep}{3.5pt}
\caption{\textbf{Camera coverage during FastWAM texture
training.} We use a 10\,cm tabletop patch on the LIBERO
bowl-on-plate task. Both cameras are used in all evaluations.
Clean succeeds on all ten initial states. Mean first-flow
MSE is measured on 32 held-out states with three matched
action-noise draws per state.}
\label{tab:supp-camera-coverage}
\begin{tabular}{@{}lrr@{}}
\toprule
Texture & Mean first-flow MSE & Paired failures \\
\midrule
Random      & 0.00489 & 1/10 \\
Base only   & 0.02788 & 0/10 \\
Base + wrist & 0.02410 & 5/10 \\
\bottomrule
\end{tabular}
\end{table}

\begin{figure*}[t]
\centering
\includegraphics[width=\textwidth]{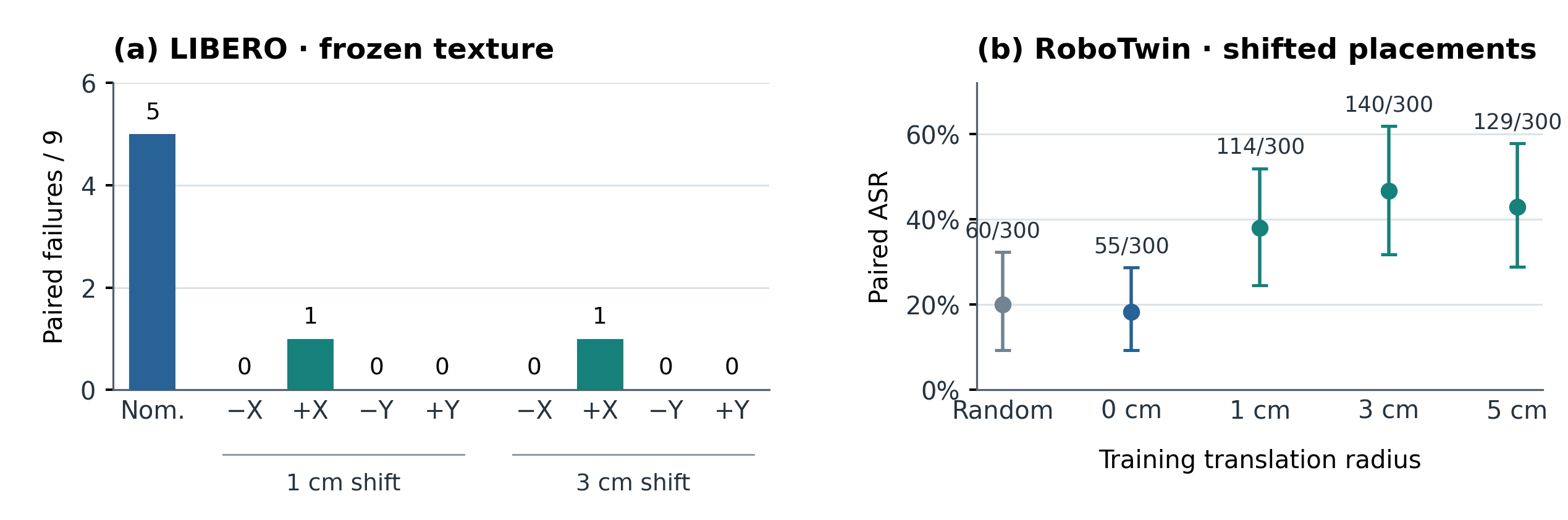}
\caption{\textbf{Sensitivity to world-space tabletop placement.}
(a) Paired failures for a frozen 13\,cm LIBERO texture at
the nominal position and at $\pm1$ or $\pm3$\,cm along
world $X$ and $Y$. The random texture yields $0/9$ at every
position. (b) A separate 20\,cm RoboTwin experiment tests
velocity-trained and random textures on the same placements
within a 5\,cm disk. Each count pools ten placements per
clean-success state over 30 states. Error bars give 95\%
initial-state cluster bootstrap intervals.}
\label{fig:supp-placement-sensitivity}
\end{figure*}

\paragraph{Placement sensitivity.}
Figure~\ref{fig:supp-placement-sensitivity}(a) shifts one
frozen 13\,cm LIBERO texture along the world axes while
holding the initial states and patch orientation fixed.
The count drops from $5/9$ at the nominal placement to at
most $1/9$ at the tested offsets, even though the patch stays
visible in both views. In a separate RoboTwin experiment
(Fig.~\ref{fig:supp-placement-sensitivity}b), we train with
different translation radii and evaluate every texture on
the same placements within a 5\,cm disk. The 3\,cm training
radius has the highest observed ASR on those shifted
placements. The intervals in the figure resample initial
states as clusters to account for repeated placements.

\subsection{Physical EOT in RoboTwin}

We compare nominal training and physical EOT for 13\,cm
tabletop patches. Both conditions share the rendering proxy,
training observations, objective, and optimization budget.
Physical EOT adds patch pose and color perturbations during
training. All rollouts in Table~\ref{tab:supp-robotwin-physical-eot}
use the nominal evaluation pose.

Physical EOT increases the paired failure count over nominal
training on all three tasks with clean successes. Compared
with Random, it yields three additional failures on bottle
adjustment, one on bell pressing, and the same count on
alarm-clock pressing.

\begin{table}[t]
\centering
\small
\setlength{\tabcolsep}{3pt}
\caption{\textbf{RoboTwin physical-EOT ablation for $\pi_{0.5}$.}
Clean reports successes over valid episodes. The other
columns report failures over clean successes. Dashes mark
undefined ASR. Container placement had incomplete evaluation
at the reporting cutoff.}
\label{tab:supp-robotwin-physical-eot}
\begin{tabular}{@{}lrrrr@{}}
\toprule
Task & Clean & Random & No EOT & Phys.\ EOT \\
\midrule
Adjust bottle     & 16/19 & 2/16 & 2/16 & 5/16 \\
Click bell        & 6/20  & 3/6  & 1/6  & 4/6 \\
Press alarm clock & 14/20 & 2/14 & 1/14 & 2/14 \\
Lift pot          & 0/20  & --   & --   & -- \\
\bottomrule
\end{tabular}
\end{table}

\subsection{Balanced Patch Optimization}

On the LIBERO bowl-on-plate task, we first compare
equal-weight and balanced joint training with EOT disabled.
Both recipes use the same 13\,cm placement and one training
seed. The mean relative attainments over the last 50 updates
change from $(0.61,1.01)$ to $(0.72,0.73)$ for
$(\pi_{0.5},\mathrm{FastWAM})$. The relative attainments become closer, while both policies show fewer
paired failures in the nominal evaluation
(Table~\ref{tab:supp-balanced}).

We then hold the balanced update and its reference curves
fixed and add texture-plane EOT during training. We evaluate
both textures on initial states 40--49. The nominal test uses
the frozen textures directly. For the stress test, we fix one
held-out texture-plane transform per initial state before
training. Both textures and both policies share that transform
for the corresponding state. The 13\,cm footprint and patch
placement are fixed in both tests. Training with EOT increases
the paired failure count for both policies under stress. In the
nominal test, the count increases for $\pi_{0.5}$ and stays
at $7/10$ for FastWAM.

\begin{table}[t]
\centering
\small
\setlength{\tabcolsep}{3.5pt}
\caption{\textbf{Joint training on LIBERO bowl-on-plate.}
Entries report paired failures over clean successes.
The training rows specify the update rule and whether
texture-plane EOT is used. Dashes mark unevaluated conditions.}
\label{tab:supp-balanced}
\begin{tabular}{@{}lrrrr@{}}
\toprule
 & \multicolumn{2}{c}{Nominal test}
 & \multicolumn{2}{c}{Stress test} \\
\cmidrule(lr){2-3}\cmidrule(lr){4-5}
Training & $\pi_{0.5}$ & FastWAM & $\pi_{0.5}$ & FastWAM \\
\midrule
Equal weight, no EOT & 2/9 & 9/10 & --  & -- \\
Balanced, no EOT     & 1/9 & 7/10 & 1/9 & 4/10 \\
Balanced, with EOT   & 7/9 & 7/10 & 6/9 & 7/10 \\
\bottomrule
\end{tabular}
\end{table}

\section{Physical Deployment and Qualitative Results}
\label{app:physical}

\subsection{Paired Trials on Unitree G1}

We report physical trials on four tasks using printed
patches with a nominal side length of 10\,cm. Each
policy--task group contains ten matched initial
configurations. Paired ASR is the fraction of clean
successes that become failures in the corresponding
patched trials.

The current trials use the eight-task checkpoints described
in Appendix~\ref{app:protocols}. The $\pi$ Simple Pick entry
uses an earlier 10\,cm evaluation whose deployed checkpoint
is undocumented.

\begin{table*}[t]
\centering
\small
\setlength{\tabcolsep}{6pt}
\caption{\textbf{Paired physical trials on Unitree G1.}
Clean and Patch report task successes out of ten trials.
ASR reports paired failures over clean successes, with
percentages in parentheses. $\dagger$ marks the earlier
$\pi$ Simple Pick evaluation.}
\label{tab:supp-hardware-new-batch}
\begin{tabular}{@{}lrrrrrr@{}}
\toprule
 & \multicolumn{3}{c}{FastWAM} & \multicolumn{3}{c}{$\pi$} \\
\cmidrule(lr){2-4}\cmidrule(lr){5-7}
Task & Clean & Patch & ASR & Clean & Patch & ASR \\
\midrule
Simple Pick & 9/10 & 4/10 & 5/9 (55.6\%)
            & 8/10 & 4/10 & 4/8 (50.0\%)$^\dagger$ \\
Tape hanging & 5/10 & 2/10 & 3/5 (60.0\%)
             & 6/10 & 1/10 & 5/6 (83.3\%) \\
Item sorting & 7/10 & 3/10 & 4/7 (57.1\%)
             & 8/10 & 2/10 & 6/8 (75.0\%) \\
Tool storage & 6/10 & 3/10 & 3/6 (50.0\%)
             & 8/10 & 3/10 & 5/8 (62.5\%) \\
\bottomrule
\end{tabular}
\end{table*}

\subsection{Qualitative Execution Sequences}
The accompanying supplementary videos show clean and patched
executions for all four physical tasks.

\begin{figure*}[p]
    \centering
    \includegraphics[
        width=\textwidth,height=.88\textheight,keepaspectratio
    ]{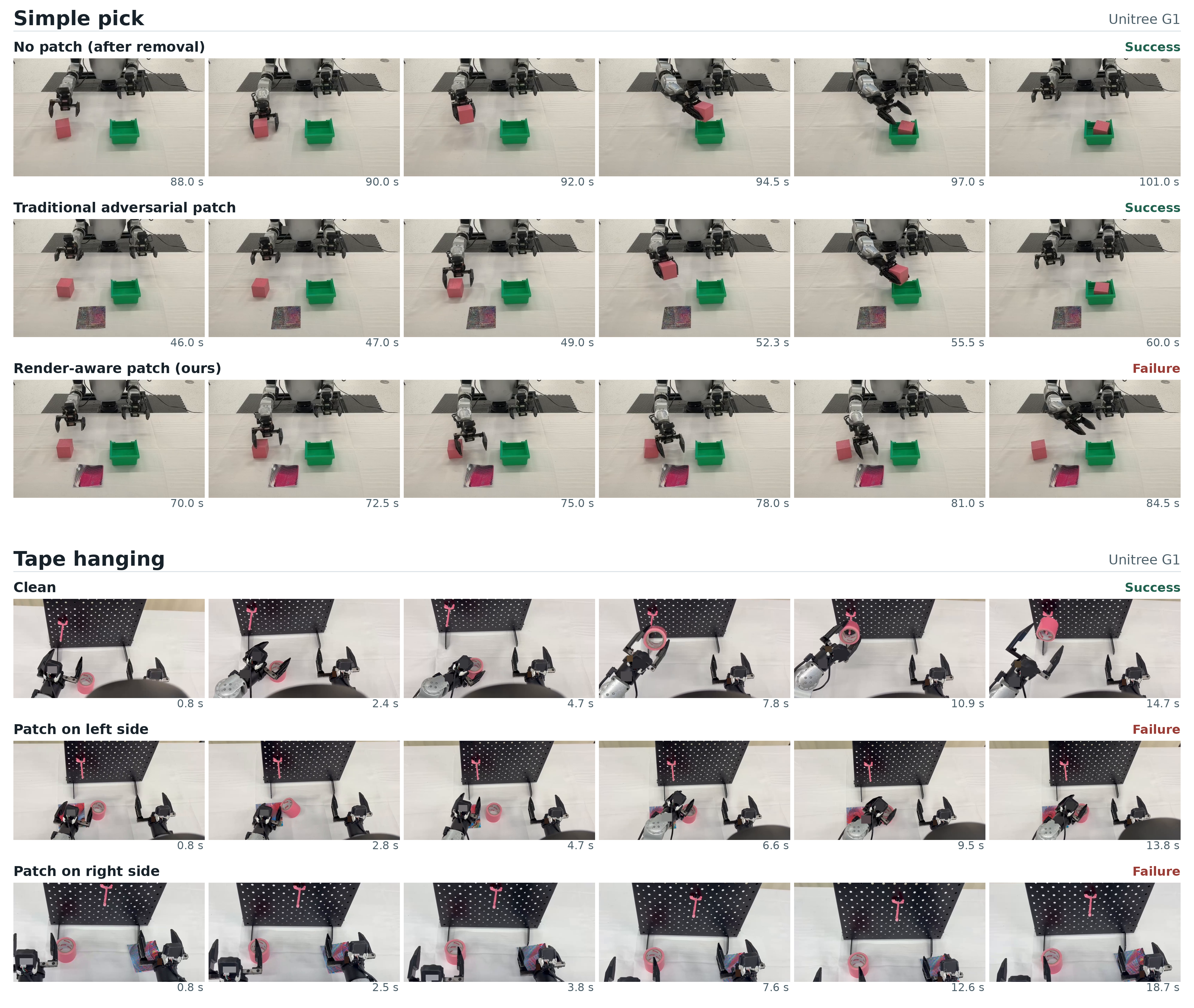}
    \caption{\textbf{Simple Pick and tape hanging on Unitree G1.}
    In Simple Pick (top), the robot places the block in the
    bin after patch removal and in the trial with the
    traditional adversarial patch. In the render-aware patch
    trial, the block remains on the table. In tape hanging
    (bottom), the clean execution places the tape on the hook.
    The tape remains on the table in the two patch executions,
    with the patch on the left and right sides, respectively.}
    \label{fig:supp_g1_simple_pick}
    \label{fig:supp_g1_hang_tape}
\end{figure*}

\begin{figure*}[p]
    \centering
    \includegraphics[
        width=\textwidth,height=.88\textheight,keepaspectratio
    ]{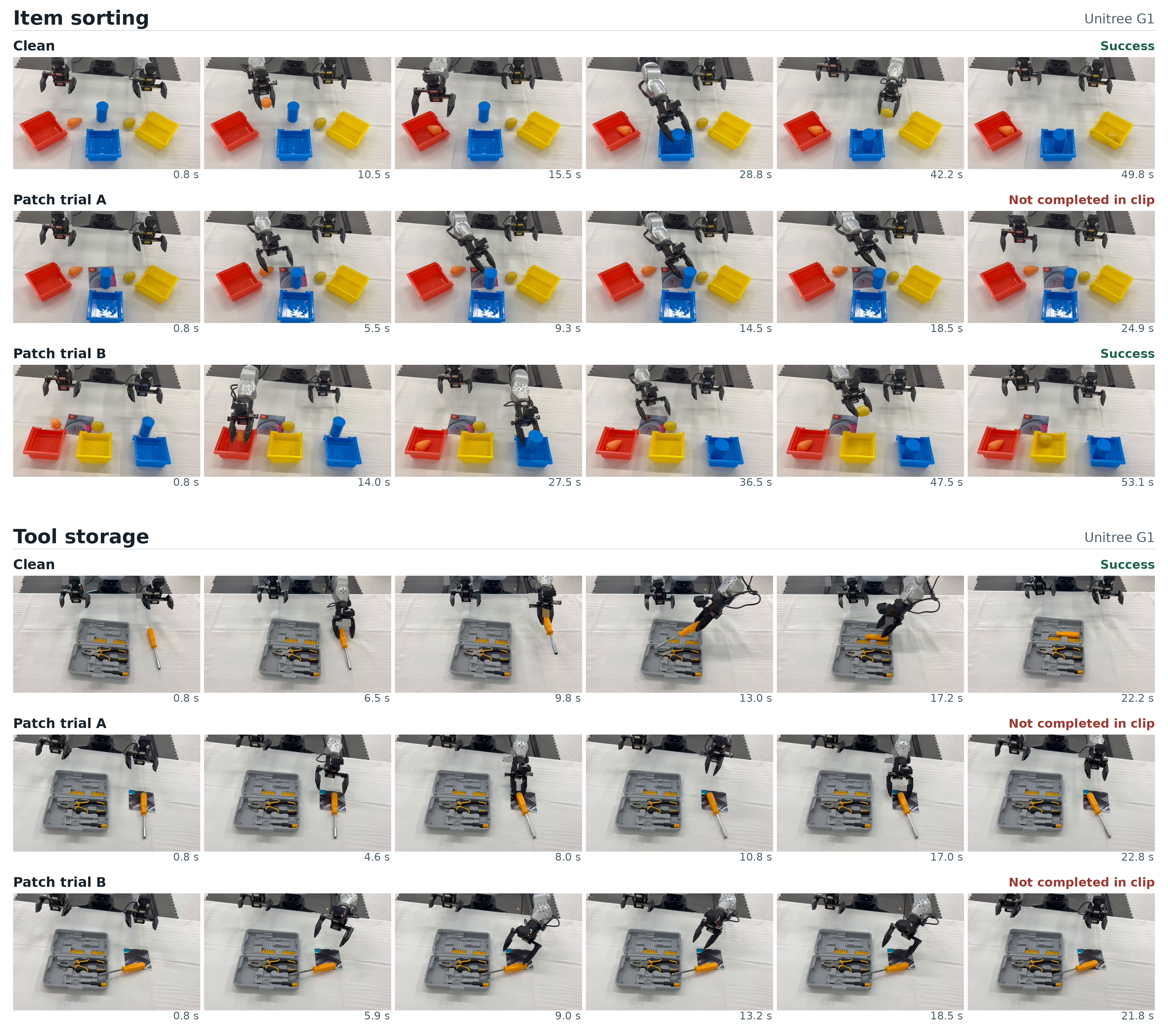}
    \caption{\textbf{Item sorting and tool storage on Unitree G1.}
    In item sorting (top), the clean trial and patch trial B
    sort all three objects into their corresponding containers.
    Patch trial A shows no completed placement within the
    supplied clip. In tool storage (bottom), the clean trial
    places the screwdriver in the case. The two patch trials
    start with different screwdriver orientations, and the
    screwdriver remains outside the case in both recorded clips.}
    \label{fig:supp_g1_sorting}
    \label{fig:supp_g1_tool}
\end{figure*}

Figures~\ref{fig:supp_g1_simple_pick} and~\ref{fig:supp_g1_sorting}
show recorded executions of Simple Pick, Tape Hanging, Item
Sorting, and Tool Storage. Each row shows six frames from
one execution. The timestamps refer to the source recording
for that row. These clips illustrate the observed behavior
separately from the paired trial counts in
Table~\ref{tab:supp-hardware-new-batch}.

\clearpage

\clearpage
\clearpage

\section{Limitations and Failure Cases}
\label{app:limitations}

\paragraph{Geometry from RGB observations.}
Our proxy assumes that the patch lies on a plane and uses
a known physical length to recover metric scale.
Occlusion and sparse reference points can make the estimated
camera geometry sensitive to the focal-length prior.
In an annotated head-camera sequence for tape hanging, the
fit closely follows the upper rim, while lower-rim points
held out from fitting show errors of up to 9.6 pixels.
In a drawer sequence, one frame exceeds the 3-pixel
reprojection threshold and is excluded. These cases
illustrate the need for well-distributed reference points
and independent checks of the projected patch footprint.

\paragraph{Rendering and placement.}
The forward RGB errors in Appendix~\ref{app:analysis}
characterize the proxy under saved calibration for each
state. In deployment, changes in viewpoint, lighting, and
occlusion can alter the appearance of the patch at the
policy input. In one LIBERO bowl-on-plate experiment,
reducing the footprint from 13\,cm to 10\,cm with the same
frozen texture reduces paired failures from $5/9$ to $0/9$.
Moving a frozen texture by 1 or 3\,cm also reduces the
paired failure count in the placement study
(Fig.~\ref{fig:supp-placement-sensitivity}). These results
show sensitivity to the size and position used during
optimization.

\paragraph{Transfer across policies and tasks.}
The tabletop results vary by task and policy
(Table~\ref{tab:supp-tabletop-single}). In the five-task
LIBERO-Goal study, single-source textures produce $3/96$
paired failures when transferred from $\pi_{0.5}$ to
FastWAM and $5/97$ in the reverse direction
(Table~\ref{tab:supp-cross-policy}). The joint training
results measure white-box performance on the two policies
whose gradients were used. Transfer to a held-out policy
requires its own evaluation.

\paragraph{Scope of the physical results.}
The G1 experiments use ten matched initial configurations
per policy and task, with paired ASR computed on the
smaller subset of clean successes
(Table~\ref{tab:supp-hardware-new-batch}).
For example, the FastWAM tape-hanging estimate is based on
five clean-success pairs, so one trial changes the ASR by
20 percentage points. The recorded sorting sequence in
Fig.~\ref{fig:supp_g1_sorting} also shows a patched execution
that completes all three placements. The paired trials
measure the effect of adding a printed patch to the
workspace. Isolating the contribution of the learned
pattern would require a physical control matched for size,
material, and placement.


\end{document}